%% file: main.tex
\documentclass[]{antgroup}
\PassOptionsToPackage{numbers, compress}{natbib}
\usepackage{antgroup}

\usepackage{graphicx}
\usepackage{float}  
\usepackage{tikz}
\usetikzlibrary{positioning,arrows.meta}
\usepackage{todonotes}
\usepackage{multirow}
\usepackage{amsmath}
\usepackage{cleveref}
\usepackage{caption}
\usepackage{subcaption}
\usepackage{multicol}
\usepackage{amssymb}
\usepackage{array}
\usepackage{bm}
\usepackage{enumitem}
\usepackage{algorithm}
\usepackage{algpseudocode}
\usepackage{tabularx}
\usepackage{booktabs} 
\usepackage{bbm}
\usepackage{makecell}
\usepackage{wrapfig}
\usepackage{colortbl}
\usepackage{threeparttable}
\usepackage{fontawesome5}
\usepackage[normalem]{ulem}
\usepackage{changepage}
\usepackage{xspace}
\usepackage{longtable}
\usepackage{ltablex}
\useunder{\uline}{\ul}{}

\usepackage{mdframed}
\usepackage{placeins}

\usepackage{xcolor}

\usepackage{iftex}
\ifPDFTeX
    \usepackage[T1]{fontenc}
    \newcommand{\promptcodefont}{\ttfamily}
    \newcommand{\promptcjkchar}[1]{#1}
\else
    \usepackage{fontspec}
    \newfontfamily\promptcodefont[Scale=MatchLowercase]{lmmono10-regular.otf}
    \newfontfamily\promptcjkfont{FandolSong-Regular.otf}
    \newcommand{\promptcjkchar}[1]{{\promptcjkfont #1}}
\fi
\tcbuselibrary{listings,breakable,skins}
\lstdefinestyle{reportprompt}{
    basicstyle=\promptcodefont\footnotesize,
    language={},
    columns=fullflexible,
    keepspaces=true,
    showstringspaces=false,
    breaklines=true,
    breakatwhitespace=false,
    breakindent=1em,
    tabsize=2,
    upquote=true,
    numbers=none,
    aboveskip=0pt,
    belowskip=0pt,
    literate={是}{{\promptcjkchar{是}}}2 {否}{{\promptcjkchar{否}}}2
}
\newtcblisting{promptbox}[1]{
    enhanced,
    breakable,
    listing only,
    listing options={style=reportprompt},
    colback=gray!5,
    colframe=gray!40,
    colbacktitle=gray!12,
    coltitle=black,
    fonttitle=\bfseries\small,
    title={#1},
    boxrule=0.4pt,
    arc=1pt,
    left=7pt,
    right=7pt,
    top=6pt,
    bottom=6pt,
    before skip=10pt,
    after skip=12pt
}

\definecolor{LightGray}{gray}{0.9}
\definecolor{myPink}{HTML}{EE6B98}
\definecolor{myBlue}{HTML}{6BB8FA}
\definecolor{myPurple}{HTML}{9F63F0}
\definecolor{myBlueBase}{HTML}{147BFF}
\definecolor{ptcol}{HTML}{1F4E79}    
\definecolor{sftcol}{HTML}{2E7D32}   
\definecolor{prefcol}{HTML}{B5651D}  
\definecolor{gencol}{HTML}{6A4C93}   
\definecolor{rootcol}{HTML}{4A4A4A}  
\definecolor{objcol}{HTML}{B03A2E}   
\definecolor{polcol}{HTML}{2E7D32}   

\newcommand{\keypoint}[2]{%
  \begingroup
  \setlength{\fboxsep}{4pt}%
  \noindent\colorbox{#1!8}{%
    \begin{tabular}{@{\color{#1}\vrule width 2pt\hspace{0.65em}}%
                    p{\dimexpr\columnwidth-2\fboxsep-2pt-0.65em\relax}@{}}
      \textcolor{#1!80!black}{%
        \makebox[1.35em][l]{\raisebox{0.08ex}{\textcircled{\scriptsize\bfseries ?}}}%
        \textbf{#2}}
    \end{tabular}%
  }\par\nobreak\vspace{3pt}
  \endgroup
}

\newcommand{\resultbox}[3]{%
    \par
    \noindent\begingroup
    \setlength{\fboxsep}{5pt}%
    \colorbox{#1!8}{%
      \begin{tabular}{@{\color{#1}\vrule width 2pt\hspace{0.65em}}%
                      p{\dimexpr\linewidth-2\fboxsep-2pt-0.65em\relax}@{}}
        \textcolor{#1!80!black}{\ensuremath{\blacktriangleright}}\hspace{0.45em}%
        \textbf{#2.} #3
      \end{tabular}%
    }\par
    \endgroup
    \vspace{-0.2\baselineskip}%
  }

\renewcommand\thefootnote{}

\title{TableJEV: Evaluating and Adapting Typed-Decision Models for Tabular Classification}

\newcommand{\TabJEVRepoLink}{\url{https://github.com/CatherineHao/TableJEV}}

\author{\centering
Zhi Tu$^{1,*}$,
Jianing Hao$^{1,*}$,
Shuai Fang$^1$,
Lirong Gao$^1$,
Yudong Chen$^1$,
Zihua Xiong$^1$,
Leilei Gan$^2$,
Fei Wu$^2$,
Sheng Guo$^{1,\dag}$
}

\affiliation{$^1$MYBank\quad}
\affiliation{$^2$Zhejiang University}

\begin{document}
\maketitle
\footnotetext{* indicates equal contribution, and $\dag$ indicates technical leads.}
\renewcommand{\thefootnote}{\arabic{footnote}}

\input{src/0_abstract}

\input{src/1_intro}
\input{src/2_setup}
\input{src/3_analysis}
\input{src/3_1_train}
\input{src/4_discussion}
\input{src/5_conclusion}

\bibliographystyle{antgroup}
\bibliography{ref/Top,ref/reference}

\clearpage
\input{src/x_appendix}

\end{document}

%% file: src/0_abstract.tex
\begin{abstract}
Typed-decision models such as JEV return scores for a fixed set of candidate classes, so classification does not require parsing a generated answer. We evaluate released open- and closed-source decision models on 12 tabular classification datasets in a zero-shot setting. We compare them with general-purpose and table-specialized large language models (LLMs), using gradient-boosted trees trained on each dataset as a supervised reference. We report AUC, average precision, macro-F1, and latency, and study model scale, input format, in-context demonstrations, reasoning mode, and supervised fine-tuning (SFT). Decision models have the highest mean scores among zero-shot models for both binary and multiclass tasks. The best model depends on the task type and metric, while trained trees perform better on most datasets. Balanced data augmentation (Data Aug) improves more dataset--metric pairs over StartLux-Decision before fine-tuning than the other SFT settings. These gains depend mainly on including training data from the target source. Excluding that source gives no average AUC improvement over the model before fine-tuning.
Training on the larger T4 Filter dataset gives mixed results across tasks.
Larger StartLux-Decision models perform better on average, and selected in-context examples improve AUC on the two tasks tested. AutoThink requires $25$--$108\times$ the latency of Instant without consistent gains in classification performance. We release the Data Aug SFT dataset, the fine-tuned TableJEV-SFT checkpoint, and the code and configurations at \TabJEVRepoLink.
\end{abstract}

%% file: src/1_intro.tex
\section{Introduction}
\label{sec:intro}

Tabular classification is used in credit risk assessment, insurance, healthcare, and customer analysis~\citep{ye2025llmdt,borisov2024tabularsurvey}. Each record contains numerical and categorical attributes, and the prediction depends on their meanings and interactions. Gradient-boosted trees learn these relationships from labeled records and remain standard supervised baselines~\citep{chen2016xgboost,grinsztajn2022trees}.

Tabular foundation models such as TabPFN and TabICLv2 learn from synthetic tables and use labeled records from the target task as context at inference time~\citep{hollmann2025tabpfn,qu2026tabiclv2}. They use structured features directly and provide a useful comparison for adaptation with task-specific labels.

Large language models (LLMs) can classify records zero-shot when the records are converted to text. This conversion must preserve the link between each field and its value.
TabLLM studies text representations for zero- and few-shot classification~\citep{hegselmann2023tabllm}. Other methods represent table structure directly: TableGPT2 uses an encoder for schema and cell information~\citep{su2024tablegpt2}, while VisTR renders time-series tables to represent temporal patterns~\citep{hao2026vistr}.

Typed-decision models such as Jev~\citep{typesafe2026jev} directly score candidate answers. A request includes a state, a question, and candidate answers. The returned scores support classification, ranking, and threshold-based decisions without output parsing.
\citet{zhang2026typedtabular} evaluate typed-decision models on row classification, fact verification, and anomaly detection. They compare predictive performance and API latency, study in-context examples, and find that changes to table presentation can alter predictions even when the information is unchanged. 

We introduce TableJEV, an evaluation and adaptation study of typed-decision models for tabular classification. We broaden the classification benchmark and study supervised fine-tuning (SFT), focusing on how training data affect performance and transfer across sources. We compare decision models with general-purpose LLMs and the table-specialized TabuLa-8B and TableGPT-R1~\citep{gardner2024tabula,yang2025tablegptr1}.
The benchmark includes two closed-source and six open-source decision models, three LLM classifiers, and three gradient-boosted tree baselines trained on each of the 12 tabular classification datasets. We report AUC, average precision, macro-F1, and inference latency.
We also evaluate different model scales within the same typed-decision model series.
We compare SFT using task-specific, augmented, and external tabular data. We then test how much the gains from Data Aug depend on training examples from the target source by excluding each source group in turn. The report addresses three research questions: 
\begin{itemize} \item \textbf{RQ1: Benchmark performance.} How do pretrained decision models compare with general-purpose and table-specialized LLMs on 12 tabular classification datasets in predictive quality, response coverage, and latency? Dataset-trained trees provide a supervised reference (Section~\ref{sec:overall_performance}). 
\item \textbf{RQ2: Factors affecting performance.} How do model scale, input format, in-context demonstrations, and reasoning mode change prediction quality and inference cost (Section~\ref{sec:factors})? 
\item \textbf{RQ3: Supervised adaptation and transfer.} Can supervised fine-tuning improve typed-decision models for tabular classification, and do these improvements generalize across tasks (Section~\ref{sec:sft})? 
\end{itemize}

We release the 60,000-example Data Aug SFT training dataset, the fine-tuned TableJEV-SFT checkpoint, and the code and configurations for data construction, training, and evaluation through the project repository at \TabJEVRepoLink.

%% file: src/2_setup.tex
\section{Evaluation Framework}
\label{sec:framework}
\subsection{Task and Datasets}
\label{sec:task_definition}
\label{sec:datasets}
We study row-level tabular classification: given a record and a fixed set of candidate classes, a model assigns a score to each class and predicts the highest-scoring one.
Typed-decision models are compared with general-purpose and table-specialized LLMs and with supervised gradient-boosted trees.

Table~\ref{tab:datasets} summarizes 12 benchmark configurations: ten binary tasks and two multiclass tasks, spanning 686--48,842 records and 4--301 features.
Car has four classes and Communities has three.
CalHousing uses binary labels indicating whether house value exceeds the dataset median.
Income and Adult come from the same source but use non-overlapping records and different feature sets: Income contains 12 fields expressed in natural language, whereas Adult contains 14 fields.
The original CalHousing records also use natural-language descriptions; we extract structured fields from these descriptions when required by the input format.

\begin{table}[t]
    \centering
    \caption{Overview of the evaluation datasets. The majority-class proportion is the percentage of records belonging to the most frequent class. Income and Adult come from the same source but use non-overlapping records.}
    \label{tab:datasets}
    \small
    \setlength{\tabcolsep}{5pt}
    \begin{tabular}{@{}lcrrrr@{}}
        \toprule
        \textbf{Dataset} & \textbf{Task} & \textbf{\# Classes} & \textbf{\# Records}
        & \textbf{\# Features} & \textbf{Majority Class (\%)} \\
        \midrule
        Blood       & \multirow{10}{*}{Binary} & \multirow{10}{*}{2} & 748 & 4 & 76.20 \\
        Credit-G    &  &  & 1000 & 6 & 70.00 \\
        CalHousing  &  &  & 20640 & 8 &  50.01 \\
        Heart       &  &  & 918 & 11 & 55.34 \\
        Income      &  &  & 48842 & 12 & 76.07 \\
        Adult       &  &  & 48842 & 14 & 76.07 \\
        Bank        &  &  & 45211 & 16 & 88.30 \\
        Myocardial  &  &  & 686 & 91 & 77.84 \\
        Ecom-offers &  &  & 26445 & 120 & 63.97 \\
        Homesite-insurance &  &  & 16295 & 301 & 80.68 \\ 
        \arrayrulecolor{gray}
        \cmidrule{1-6}
        \arrayrulecolor{black}
        Car         & \multirow{2}{*}{Multiclass} & 4 & 1728 & 6 & 70.02 \\
        Communities & & 3 & 1994 & 101 & 34.05 \\
        \bottomrule
    \end{tabular}
\end{table}

\subsection{Models}
\label{sec:models}
We evaluate two closed-source decision models, Jev-1.14.0~\citep{typesafe2026jev} and GPT-6-Luna-Decision~\citep{openai2026decisions}, through their APIs.
The open-source decision models include CLM~\citep{kwok2026clm}, imajev~\citep{garg2026imajev}, JevEmbed~\citep{hitstmg2026jevembed}, Nimble~\citep{nimble2026}, Quyet~\citep{quyet2026}, and StartLux-Decision~\citep{startlux2026}.
Table~\ref{tab:performance} lists their backbones; StartLux-Decision uses Instant mode in the main benchmark.

LLM baselines include the general-purpose Qwen3.5-9B and two table-specialized models: TabuLa-8B~\citep{gardner2024tabula}, based on Llama3-8B, and TableGPT-R1~\citep{yang2025tablegptr1}, based on Qwen3-8B.
Supervised baselines are XGBoost~\citep{chen2016xgboost}, LightGBM~\citep{ke2017lightgbm}, and CatBoost~\citep{prokhorenkova2018catboost}.

\subsection{Evaluation Protocol}
\label{sec:protocol}
For the main benchmark, we split each dataset into training, validation, and test sets in a $6{:}2{:}2$ ratio using stratified sampling and random seed 42. This preserves class proportions across the splits. 
These splits apply to the evaluation datasets. The SFT data come from separate source pools that do not overlap with the evaluation records.
All classification metrics are computed on held-out test records.
The main benchmark evaluates pretrained models zero-shot, without fine-tuning or labeled examples from the benchmark tasks. Tree baselines are trained on the corresponding training set and therefore use task-specific labels.

Inputs combine a record, a task description, and candidate classes in each model's format (Appendix~\ref{app:prompt}). We use the same metric definitions for all models. Appendix~\ref{app:evaluation} explains how class scores are obtained from each model.
JevEmbed's Ecom-offers and Homesite-insurance results are not reported because inputs exceed its configured 1,024-token context limit. We exclude records when a model refuses to answer or fails to finish reasoning, so some models are evaluated on only part of the test set.

\subsection{Metrics and Efficiency}
\label{sec:metrics}
We report the area under the receiver operating characteristic curve (AUC), average precision (AP), and macro-F1 (mF1), all with higher values indicating better performance.
For binary tasks, AUC and AP use the designated positive class; for multiclass tasks, they are macro-averaged over one-versus-rest evaluations.
Macro-F1 averages class-wise F1 over all target classes.
Cross-dataset summaries are arithmetic means of per-dataset scores; differences multiplied by 100 are reported in percentage points.

Open-source decision-model latency is measured on a single NVIDIA A800 GPU with 80\,GB memory; closed-source latency includes API serving and network overhead.
We report mean latency over 30 randomly sampled records per dataset and record the corresponding input token counts.
We study model scale, input format, in-context examples, and reasoning mode in RQ2, and supervised fine-tuning in RQ3.

%% file: src/3_analysis.tex
\section{RQ1: Benchmark Performance}
\label{sec:overall_performance}
\keypoint{ptcol}{RQ1: How well do JEV-style typed-decision models perform on tabular classification?}

\subsection{Main Results}
Table~\ref{tab:performance} reports mean performance for zero-shot JEV-style models and other pretrained language models. Trees are trained on each dataset and provide a supervised reference.
\input{tab/benchmark_average}

Trees have the highest mean in all six columns and lead on all three metrics for 10 of 12 datasets. Among zero-shot models, Quyet (Gemma4-31B) leads binary AUC and AP, StartLux-Decision (27B-Instant) leads binary macro-F1, and JEV-1.14.0 leads all three multiclass means. The leading zero-shot model therefore depends on task type and metric. Decision models lead on Ecom-offers, though its highest AUC remains below 0.6.

Compared with the general-purpose Qwen3.5-9B backbone, Nimble and StartLux-Decision improve macro-F1 more consistently than AUC or AP. On Blood, Qwen3.5-9B has the highest AUC but lower macro-F1 than the adapted 9B models. High AUC therefore does not imply high macro-F1. Each model uses its own prompt and method for computing class scores.

Performance of table-specialized LLMs also varies across datasets. TabuLa-8B leads the pretrained models in AUC on Income and Adult but performs poorly on several other tasks; TableGPT-R1 does not consistently outperform the decision models. Refusals and unfinished reasoning limit coverage for some models.

\subsection{Inference Efficiency}
\begin{figure}[htb]
    \centering
    \includegraphics[width=0.98\linewidth]{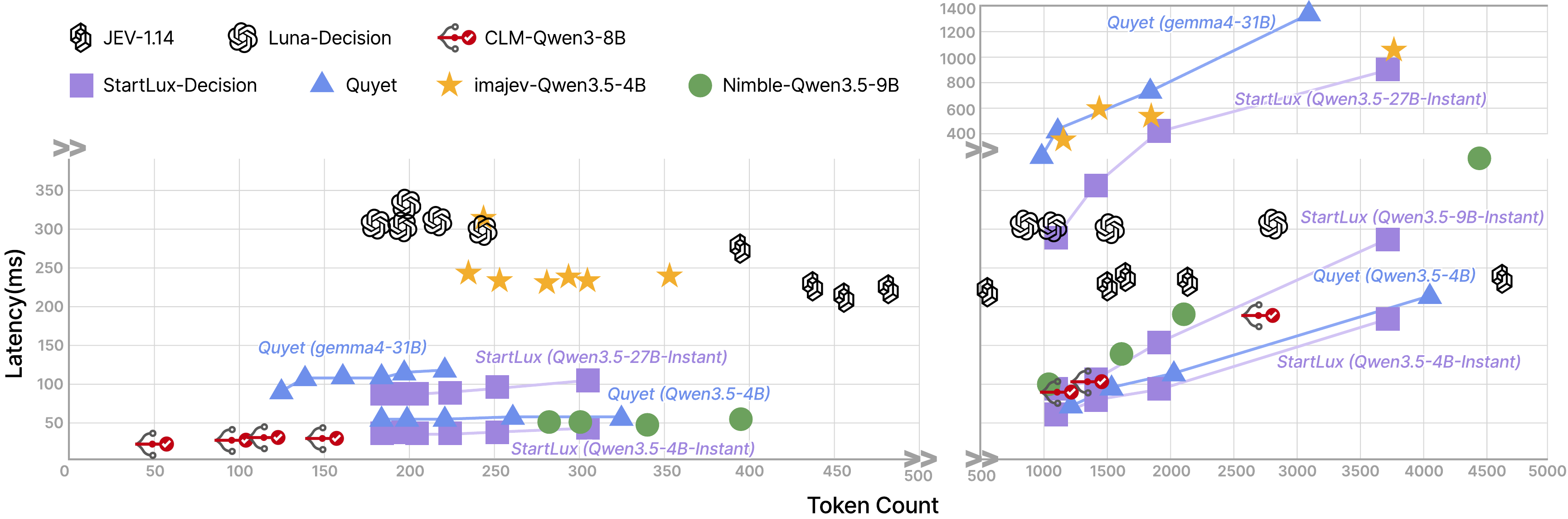}
    \caption{Mean inference latency versus input token count, measured over 30 sampled records per dataset. The horizontal ranges of 0--500 and 500--5,000 tokens use different scales; the vertical axis is broken. API measurements include serving and network overhead.}
    \label{fig:latency}
\end{figure}

In Figure~\ref{fig:latency}, API latency varies little with input length, whereas local decision-model latency generally increases with token count and model size. At around 1,100 input tokens, StartLux-Decision 27B requires approximately $4.7\times$ the latency of 4B. API timings include serving and network overhead.

AutoThink latency also depends on whether reasoning is triggered and how many tokens are generated. Section~\ref{sec:reasoning_mode} compares its predictive scores and latency with those of Instant.

\resultbox{myBlueBase}{Takeaway}{The best zero-shot model depends on the task type and metric. Trees trained on each dataset perform better overall.}

\FloatBarrier
\section{RQ2: Factors Affecting Performance}
\label{sec:factors}
\keypoint{ptcol}{RQ2: What factors affect the performance of JEV-style typed-decision models?}

\subsection{Model Scale}
\label{sec:model_scale}
We compare StartLux-Decision Instant models of different sizes. The 27B model has the highest mean AUC, AP, and macro-F1 across the 12 datasets (Table~\ref{tab:performance}) and the highest or tied-highest AUC on 10 of them (Table~\ref{tab:full_performance}). The trend differs by dataset: scaling gives little improvement on Ecom-offers or Homesite-insurance, and moving from 4B to 27B on Car increases AUC while reducing AP and macro-F1. 
Larger models perform better on average, but gains on individual datasets depend on the metric.

\subsection{Input Format}
\label{sec:input_format}
Following prior work on sensitivity to table organization~\citep{zhang2026typedtabular}, we compare key--value (KV) pairs and templated natural-language inputs using StartLux-Decision (27B-Instant). We keep field names, values, task instructions, candidate classes, and test records the same; examples and results appear in Appendix~\ref{app:input_format}. 
Natural-language inputs have higher mean scores, with AUC increasing on six datasets and decreasing on the other six. The effect of serialization depends on the dataset even when field names and values are preserved.

\subsection{Context Utilization}
\label{sec:context_utilization}
\begin{figure}[!htb]
    \centering
    \includegraphics[width=0.70\linewidth]{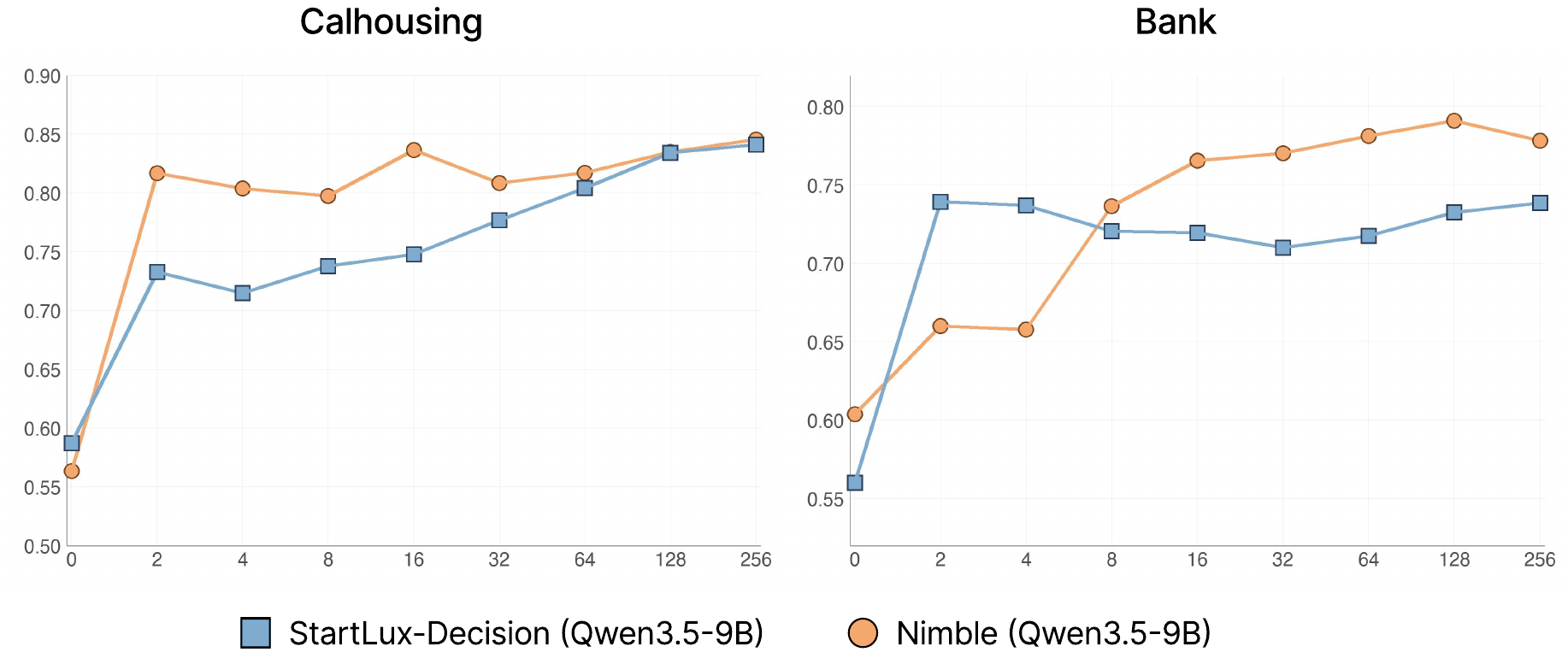}
    \captionsetup{font=footnotesize,skip=4pt}
    \caption{AUC versus the number of labeled examples on CalHousing and Bank, with equal positive and negative counts. Blue squares: StartLux-Decision (9B-Instant); orange circles: Nimble. Zero indicates no labeled examples.}
    \label{fig:context_utilization}
\end{figure}

We evaluate Nimble and StartLux-Decision (9B-Instant) on CalHousing and Bank with labeled examples selected by XGBoost and no parameter updates (Appendix~\ref{app:context_utilization}).
Both models improve AUC on both datasets (Figure~\ref{fig:context_utilization}). 
Most of the gain comes from the first few examples. Adding more examples gives smaller gains and can sometimes reduce AUC. No positive-to-negative ratio is consistently best across both models and datasets, so the number of examples and class ratio should be chosen on validation data for each task.

\FloatBarrier
\Needspace{12\baselineskip}
\subsection{Reasoning Mode}
\label{sec:reasoning_mode}
We compare Instant and AutoThink at 4B, 9B, and 27B using mean classification scores and latency across the 12 datasets. Instant returns scores in one forward pass; AutoThink generates reasoning when needed and combines scores from before and after reasoning. The full protocol appears in Appendix~\ref{app:reasoning_mode}.

In Figure~\ref{fig:reasoning_mode}, AutoThink improves macro-F1 but reduces AUC at 4B, reduces both at 9B, and gives a small AUC gain with lower macro-F1 at 27B. 
It requires roughly $25$--$108\times$ the mean latency of Instant. Smaller models sometimes generated repeated text, which we cut short using a repetition detector. 
Given these scores and latency, Instant is preferable when low latency is required.

\begin{figure}[htb]
    \centering
    \includegraphics[width=0.9\linewidth]{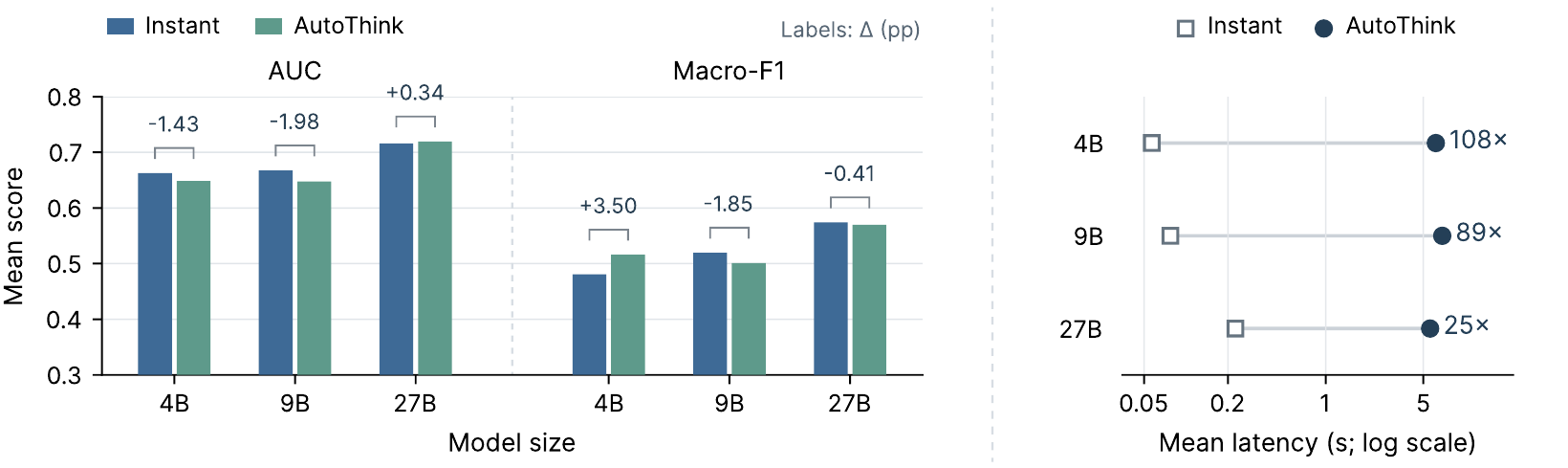}
    \caption{Instant versus AutoThink across model scales. (a) Mean AUC and macro-F1; annotations show AutoThink minus Instant in percentage points. (b) Mean latency on a logarithmic axis; multipliers are relative to Instant. Means are over the 12 configurations.}
    \label{fig:reasoning_mode}
\end{figure}

\resultbox{myBlueBase}{Takeaway}{Larger models improve mean classification performance. AutoThink requires $25$--$108\times$ the latency without consistent gains in classification performance.}

%% file: tab/benchmark_average.tex
\begin{table}[!htb]
    \centering
    \caption{Classification performance by task type (higher is better). Values are arithmetic means of per-dataset scores across 10 binary and 2 multiclass tasks. Pretrained models are evaluated zero-shot; tree models are trained on each dataset. Bold marks the best overall mean and underlining the best zero-shot mean in each metric column. JevEmbed's binary mean uses eight reported tasks because its Ecom-offers and Homesite-insurance inputs exceed the 1,024-token limit. GPT-6-Luna-Decision on Credit-G and TableGPT-R1 on Homesite-insurance use answered or completed subsets (28.5\% and 11\% coverage). Results for each dataset are in Appendix~\ref{app:full_benchmark}, Table~\ref{tab:full_performance}.}
    \label{tab:performance}
    \begin{threeparttable}
    \footnotesize
    \setlength{\tabcolsep}{4pt}
    \begin{tabular}{@{}ll*{6}{c}@{}}
        \toprule
        \multirow{2}{*}{\textbf{Model}} & \multirow{2}{*}{\textbf{Base model}}
        & \multicolumn{3}{c}{Binary tasks ($n=10$)}
        & \multicolumn{3}{c}{Multiclass tasks ($n=2$)} \\
        \cmidrule(lr){3-5}\cmidrule(lr){6-8}
        & & AUC & AP & mF1 & AUC & AP & mF1 \\
        \midrule
        \rowcolor{myblue!50}\multicolumn{8}{@{}l@{}}{\textcolor{ptcol}{\textbf{Closed-source typed-decision models}}} \\
        \multicolumn{2}{@{}l}{\textbf{JEV-1.14.0}} & 0.6894 & 0.5273 & 0.5624 & \underline{0.8520} & \underline{0.6640} & \underline{0.5990} \\
        \multicolumn{2}{@{}l}{\textbf{GPT-6-Luna-Decision}} & 0.6932 & 0.5548 & 0.5714 & 0.7925 & 0.5270 & 0.4125 \\
        \addlinespace[2pt]
        \rowcolor{myblue!50}\multicolumn{8}{@{}l@{}}{\textcolor{ptcol}{\textbf{Open-source JEV-style typed-decision models}}} \\
        \textbf{CLM} & Qwen3-8B & 0.5639 & 0.4107 & 0.3766 & 0.5745 & 0.3770 & 0.2020 \\
        \textbf{imajev} & Qwen3.5-4B & 0.5969 & 0.4523 & 0.4984 & 0.7890 & 0.5490 & 0.4430 \\
        \textbf{JevEmbed} & Qwen3-Emb-4B & 0.6213 & 0.4803 & 0.4771 & 0.7255 & 0.4920 & 0.2615 \\
        \textbf{Nimble} & Qwen3.5-9B & 0.6549 & 0.5017 & 0.4688 & 0.7890 & 0.5755 & 0.3870 \\
        \multirow{2}{*}{\textbf{Quyet}} & Gemma4-31B & \underline{0.7106} & \underline{0.5666} & 0.5594 & 0.8325 & 0.6225 & 0.4835 \\
        & Qwen3.5-4B & 0.6127 & 0.4606 & 0.4867 & 0.7965 & 0.5775 & 0.4535 \\
        \multirow{5}{*}{\textbf{StartLux-Decision}}
        & Qwen3.5-0.8B & 0.5730 & 0.4360 & 0.4822 & 0.7720 & 0.5360 & 0.2315 \\
        & Qwen3.5-2B & 0.6045 & 0.4554 & 0.4702 & 0.6705 & 0.4490 & 0.1495 \\
        & Qwen3.5-4B & 0.6295 & 0.4758 & 0.4769 & 0.8295 & 0.6510 & 0.5025 \\
        & Qwen3.5-9B & 0.6349 & 0.4905 & 0.5370 & 0.8305 & 0.6460 & 0.4330 \\
        & Qwen3.5-27B & 0.6915 & 0.5341 & \underline{0.5893} & 0.8395 & 0.6380 & 0.4985 \\
        \addlinespace[2pt]
        \rowcolor{myblue!50}\multicolumn{8}{@{}l@{}}{\textcolor{ptcol}{\textbf{Open-source LLMs as classifiers}}} \\
        \multicolumn{2}{@{}l}{\textbf{Qwen3.5-9B}} & 0.6511 & 0.4884 & 0.4554 & 0.8015 & 0.5650 & 0.3625 \\
        \addlinespace[2pt]
        \rowcolor{myblue!50}\multicolumn{8}{@{}l@{}}{\textcolor{ptcol}{\textbf{Open-source tabular LLMs}}} \\
        \textbf{TabuLa-8B} & Llama3-8B & 0.6167 & 0.4771 & 0.4735 & 0.7385 & 0.4885 & 0.2025 \\
        \textbf{TableGPT-R1} & Qwen3-8B & 0.6031 & 0.4428 & 0.4609 & 0.6850 & 0.4310 & 0.4160 \\
        \addlinespace[2pt]
        \rowcolor{myblue!50}\multicolumn{8}{@{}l@{}}{\textcolor{ptcol}{\textbf{Gradient-boosted tree models}}} \\
        \textbf{XGBoost} & --- & 0.8365 & 0.7322 & 0.7150 & 0.9310 & 0.8470 & 0.8330 \\
        \textbf{LightGBM} & --- & 0.8084 & 0.6928 & 0.7197 & 0.9230 & 0.8345 & 0.8250 \\
        \textbf{CatBoost} & --- & \textbf{0.8390} & \textbf{0.7360} & \textbf{0.7208} & \textbf{0.9330} & \textbf{0.8690} & \textbf{0.8335} \\
        \bottomrule
    \end{tabular}
    \end{threeparttable}
\end{table}

%% file: src/3_1_train.tex
\section{RQ3: Supervised Fine-Tuning}
\label{sec:sft}
\keypoint{ptcol}{RQ3: Can supervised fine-tuning improve typed-decision models for tabular classification, and do these improvements generalize across tasks?}

Prior work shows that table organization can affect predictions~\citep{zhang2026typedtabular}. We compare how three supervised fine-tuning (SFT) data settings affect classification, then test how much Data Aug gains depend on training data from the target source by excluding each source group in turn.

Starting from StartLux-Decision (Qwen3.5-27B-Instant) as Base, we compare three SFT settings (Table~\ref{tab:main_results}). Simple Mix pools labeled examples from separate task-specific source datasets. Data Aug balances their contributions using 5,000 relabeled examples per dataset. T4 Filter applies low-rank adaptation (LoRA)~\citep{hu2022lora} to a filtered classification subset of the Tremendous TabLib Trawl (T4)~\citep{gardner2024tabula}. For Data Aug, leave-one-source-group-out evaluation excludes each source group and all examples generated from it to test the role of training data from the target source.
The SFT source data contain no records from the evaluation benchmark. Appendix~\ref{app:sft} documents corpus construction and training details.

\subsection{Simple Mix: Pooled Task-Specific SFT}
Simple Mix pools separate source data for the 12 benchmark task types. These SFT source pools contain no records from the evaluation benchmark. We pool their training partitions and fine-tune StartLux-Decision (Qwen3.5-27B-Instant), while pooling their validation and test partitions separately and holding them out from training. To limit the influence of the largest sources, we sample by class and cap the Adult and Income contributions at 6,000 examples each, Bank and Ecom-offers at 12,000 each, and Homesite-insurance at 20,000. The other seven datasets contribute all available training examples. This gives 72,629 SFT training examples; the pooled SFT validation and test sets contain 78,520 and 76,870 examples. Adult and Income come from the same source but use non-overlapping records; Income is written as natural-language descriptions.

Simple Mix improves AUC and AP on 11 of 12 configurations and macro-F1 on 9 of 12 relative to Base (Table~\ref{tab:main_results}). The gains vary across datasets: on Myocardial, a small task with 686 records (Table~\ref{tab:datasets}), macro-F1 changes from 0.434 to 0.432, and Ecom-offers declines on all three metrics. SFT on the combined training data improves most scores, with declines on a few datasets and metrics.

\subsection{Data Aug: Balanced Data Augmentation}
\begin{figure*}[t]
    \centering
    \includegraphics[width=\linewidth]{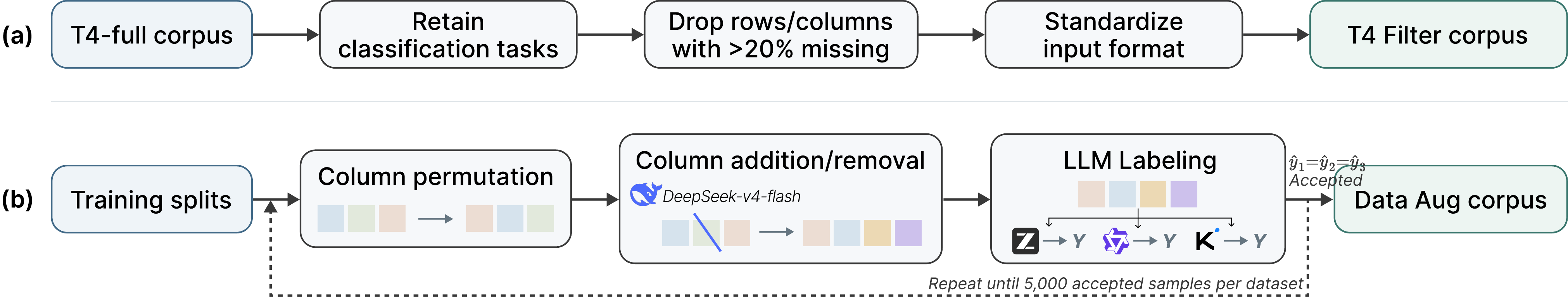}
    \caption{Construction of the T4 Filter and Data Aug corpora.
    (a) T4 Filter retains classification tasks, excludes image-classification tasks, removes rows and columns with more than 20\% missing entries, and standardizes the input format.
    (b) Data Aug starts from SFT source training partitions, reorders columns, and uses DeepSeek-v4-Flash to add or remove columns. Kimi K3, GLM-5.3, and Qwen3.8-Max separately assign new labels; examples are kept only when all three agree. Generation and relabeling repeat until each dataset contributes 5,000 accepted training examples.}
    \label{fig:sft_pipeline}
\end{figure*}

Data Aug assigns 5,000 training examples to each of the 12 task types. For records from each SFT source training partition, we reorder columns and use DeepSeek-v4-Flash to add or remove columns. The original labels are excluded from both generation and labeling inputs. Kimi K3, GLM-5.3, and Qwen3.8-Max each assign a new label to the modified record. We keep an example only when all three labels agree and use the agreed label for training. Generation and relabeling continue until the training set contains 5,000 accepted examples per dataset (60,000 total). Validation and test records are excluded. The resulting training set uses different column orders and feature sets, with the same number of examples from each dataset.
Figure~\ref{fig:sft_pipeline} summarizes construction of the T4 Filter and Data Aug corpora.

Data Aug improves 34 of the 36 dataset--metric pairs over Base, covering more pairs than Simple Mix. Its mean AP and macro-F1 are higher than those of Simple Mix, whereas mean AUC is lower. Data Aug gives broader gains over Base, while the best SFT setting depends on the metric.

\FloatBarrier
\subsection{T4 Filter: Scaling with External Training Data}
T4 Filter evaluates SFT on a larger external collection of classification tables. Starting from T4, we retain classification tasks and exclude image-classification tasks.
We remove rows and columns with more than 20\% missing entries, then apply deduplication, label-leakage, and near-duplicate filters. We convert the retained records to the training input format, giving 1,889 tables and 1,504,497 rows. We train both LoRA and full-parameter SFT on this filtered collection and report the LoRA result because it performed better.
Table~\ref{tab:main_results} compares Base, Simple Mix, Data Aug, and T4 Filter. T4 Filter improves some scores and reduces others, so the larger training set does not give consistent gains across the benchmark.

\input{tab/SFT_exp}

\subsection{Leave-One-Source-Group-Out Transfer}
\label{sec:lodo}
We use leave-one-source-group-out evaluation to test whether Data Aug gains depend on training examples from the target task. Each fold excludes all training examples from one source group and every augmented example derived from that group. Adult and Income are treated as one source group because they come from the same underlying source, although their records do not overlap. This gives 11 folds.

We keep the number of optimizer updates and processed tokens fixed across folds. Validation data from an excluded group are not used for checkpoint selection or temperature calibration; these decisions use validation data from the remaining groups only. Each fold is evaluated on all 12 benchmark test sets. The diagonal cells in Table~\ref{tab:lodo_sft} show performance on the excluded task (Adult and Income share a fold); off-diagonal cells show how excluding a source affects the other tasks. For compactness, Table~\ref{tab:lodo_sft} reports AUC.

Excluding the target source reduces AUC relative to full Data Aug in 10 of the 11 source groups. Based on the reported scores, excluded-source mean AUC across the 12 configurations is 0.7145, compared with 0.7162 for Base. Gains and declines vary by dataset, with no average cross-source AUC improvement over Base in this experiment. The gains from the current training mixture therefore depend mainly on including examples from the target source.

\resultbox{myBlueBase}{Takeaway}{Data Aug improves more dataset--metric pairs over Base, but the gains depend mainly on training data from the target source. Excluding that source gives no average AUC improvement over Base.}
\begingroup
\footnotesize
\setlength{\tabcolsep}{2pt}
\renewcommand{\arraystretch}{1.0}
\newcommand{\lodocell}[2]{%
    \cellcolor{myblue!50}#1\textsubscript{\textcolor{red!75!black}{(#2)}}%
}
\par\medskip
\begin{minipage}{\linewidth}
\centering
\captionof{table}{Test AUC after excluding one source group from Data Aug SFT.
The full-mixture Data Aug row is the reference from Table~\ref{tab:main_results}.
Blue cells mark AUC declines on the excluded source; red subscripts give changes from this reference in percentage points.
Changes use the displayed reference scores. The two blocks contain the same 11 runs.}
\label{tab:lodo_sft}
\begin{tabular}{@{}>{\raggedright\arraybackslash}p{0.19\textwidth}*{6}{c}@{}}
\toprule
\textbf{Excluded source group} & Myocardial & Blood & Credit-G & Heart & \makecell{Homesite-\\insurance} & Adult \\
\midrule
\textbf{Full Data Aug} & 0.703 & 0.735 & 0.578 & 0.931 & 0.925 & 0.899 \\
\midrule
Myocardial & \lodocell{0.5737}{-12.93} & 0.7375 & 0.5592 & 0.9420 & 0.8762 & 0.8992 \\
Blood & 0.6738 & \lodocell{0.5569}{-17.81} & 0.5553 & 0.9352 & 0.8700 & 0.8989 \\
Credit-G & 0.6897 & 0.7306 & \lodocell{0.5537}{-2.43} & 0.9491 & 0.8116 & 0.8965 \\
Heart & 0.6777 & 0.7282 & 0.5724 & \lodocell{0.8938}{-3.72} & 0.8231 & 0.8997 \\
Adult/Income & 0.7077 & 0.7402 & 0.5525 & 0.9363 & 0.8079 & \lodocell{0.8561}{-4.29} \\
Bank & 0.6978 & 0.7355 & 0.5645 & 0.9512 & 0.8974 & 0.8990 \\
Ecom-offers & 0.7051 & 0.7222 & 0.5597 & 0.9593 & 0.9203 & 0.8984 \\
Homesite-insurance & 0.6603 & 0.6871 & 0.5682 & 0.9689 & \lodocell{0.5108}{-41.42} & 0.9014 \\
Car & 0.7101 & 0.7346 & 0.5623 & 0.9311 & 0.8242 & 0.8980 \\
Communities & 0.7067 & 0.7237 & 0.5525 & 0.9604 & 0.8149 & 0.8993 \\
CalHousing & 0.7153 & 0.7186 & 0.5693 & 0.9612 & 0.9172 & 0.9008 \\
\addlinespace[5pt]
\midrule
\textbf{Excluded source group} & Bank & Ecom-offers & Income & Car & Communities & \makecell{Cal-\\Housing} \\
\midrule
\textbf{Full Data Aug} & 0.889 & 0.575 & 0.905 & 0.999 & 0.850 & 0.875 \\
\midrule
Myocardial & 0.8845 & 0.5846 & 0.9047 & 0.9995 & 0.8491 & 0.8790 \\
Blood & 0.8848 & 0.5904 & 0.9043 & 0.9993 & 0.8509 & 0.8789 \\
Credit-G & 0.8879 & 0.5828 & 0.9023 & 0.9990 & 0.8504 & 0.8764 \\
Heart & 0.8828 & 0.5848 & 0.9042 & 0.9998 & 0.8485 & 0.8828 \\
Adult/Income & 0.8835 & 0.5820 & \lodocell{0.8351}{-6.99} & 0.9997 & 0.8471 & 0.8806 \\
Bank & \lodocell{0.8296}{-5.94} & 0.5748 & 0.9055 & 0.9995 & 0.8533 & 0.8823 \\
Ecom-offers & 0.8926 & 0.5914 & 0.9052 & 0.9999 & 0.8566 & 0.8867 \\
Homesite-insurance & 0.8947 & 0.5801 & 0.9067 & 1.0000 & 0.8423 & 0.8985 \\
Car & 0.8854 & 0.5807 & 0.9038 & \lodocell{0.8786}{-12.04} & 0.8457 & 0.8792 \\
Communities & 0.8907 & 0.5958 & 0.9067 & 0.9999 & \lodocell{0.7641}{-8.59} & 0.8898 \\
CalHousing & 0.8909 & 0.5887 & 0.9078 & 0.9998 & 0.8542 & \lodocell{0.7298}{-14.52} \\
\bottomrule
\end{tabular}
\end{minipage}
\endgroup

%% file: tab/SFT_exp.tex
\begingroup
\footnotesize
\setlength{\LTcapwidth}{\textwidth}
\setlength{\tabcolsep}{2pt}
\begin{table}[!htb]
    \centering
    \footnotesize
\caption{Held-out classification results on 12 datasets under four settings (higher is better).
\textbf{Base}: StartLux-Decision (Qwen3.5-27B) without fine-tuning.
\textbf{Simple Mix}: SFT on the pooled training partitions of the 12 task-specific source datasets.
\textbf{Data Aug}: SFT on a balanced augmented training set with 5,000 examples per dataset.
\textbf{T4 Filter}: LoRA SFT on the filtered T4 subset; full-parameter SFT performed worse and is not shown.
The best result for each dataset and metric is in bold; ties are also in bold.}
\label{tab:main_results}
\begin{tabular}{@{}l*{12}{c}@{}}
\toprule
 & \multicolumn{4}{c}{\textbf{AUC}}
 & \multicolumn{4}{c}{\textbf{AP}}
 & \multicolumn{4}{c}{\textbf{mF1}} \\
 \cmidrule(lr){2-5}
 \cmidrule(lr){6-9}
 \cmidrule(lr){10-13}
 \multirow{2}{*}{\textbf{Dataset}}
 & Base & \makecell{Simple\\Mix} & \makecell{Data\\Aug} & \makecell{T4\\Filter}
 & Base & \makecell{Simple\\Mix} & \makecell{Data\\Aug} & \makecell{T4\\Filter}
 & Base & \makecell{Simple\\Mix} & \makecell{Data\\Aug} & \makecell{T4\\Filter} \\
 \midrule

 Myocardial
 & 0.595 & 0.637 & \textbf{0.703} & 0.537
 & 0.282 & 0.316 & \textbf{0.399} & 0.245
 & 0.434 & 0.432 & \textbf{0.614} & 0.434 \\

 Blood
 & 0.597 & 0.652 & \textbf{0.735} & 0.586
 & 0.344 & 0.366 & \textbf{0.527} & 0.305
 & 0.505 & 0.558 & \textbf{0.689} & 0.564 \\

 Credit-G
 & 0.538 & \textbf{0.789} & 0.578 & 0.591
 & 0.777 & \textbf{0.913} & 0.803 & 0.796
 & 0.450 & \textbf{0.627} & 0.511 & 0.384 \\

 Heart
 & 0.895 & 0.915 & \textbf{0.931} & \textbf{0.931}
 & 0.921 & 0.931 & \textbf{0.945} & 0.937
 & 0.804 & 0.804 & 0.814 & \textbf{0.849} \\

 Income
 & 0.834 & \textbf{0.906} & 0.905 & 0.853
 & 0.641 & \textbf{0.775} & 0.767 & 0.674
 & 0.719 & \textbf{0.785} & 0.770 & 0.733 \\

 Adult
 & 0.855 & \textbf{0.910} & 0.899 & 0.850
 & 0.665 & \textbf{0.779} & 0.746 & 0.665
 & 0.725 & \textbf{0.785} & 0.778 & 0.728 \\

 Bank
 & 0.849 & \textbf{0.894} & 0.889 & 0.779
 & 0.437 & \textbf{0.517} & 0.509 & 0.376
 & 0.615 & \textbf{0.678} & 0.650 & 0.626 \\

 Ecom-offers
 & \textbf{0.590} & 0.566 & 0.575 & 0.576
 & 0.465 & 0.435 & \textbf{0.480} & 0.422
 & \textbf{0.577} & 0.461 & 0.561 & 0.512 \\

 Homesite-insurance
 & 0.511 & \textbf{0.948} & 0.925 & 0.471
 & 0.197 & \textbf{0.862} & 0.803 & 0.180
 & 0.447 & \textbf{0.841} & 0.766 & 0.456 \\

 Car
 & 0.895 & 0.985 & \textbf{0.999} & 0.997
 & 0.633 & 0.868 & \textbf{0.997} & 0.953
 & 0.483 & 0.744 & \textbf{0.942} & 0.824 \\

 Communities
 & 0.784 & 0.847 & \textbf{0.850} & 0.782
 & 0.643 & \textbf{0.732} & 0.730 & 0.652
 & 0.514 & \textbf{0.699} & 0.673 & 0.520 \\

 CalHousing
 & 0.651 & \textbf{0.936} & 0.875 & 0.510
 & 0.612 & \textbf{0.939} & 0.879 & 0.487
 & 0.617 & \textbf{0.857} & 0.787 & 0.488 \\
 \bottomrule
\end{tabular}
\end{table}
\endgroup

%% file: src/4_discussion.tex
\section{Discussion}
\label{sec:diss}

\subsection{Zero-Shot and Supervised Classification}
JEV-style models provide class scores for new tasks without task-specific training. They have the highest mean zero-shot scores for both binary and multiclass tasks, with the best model depending on the task type and metric. Trees trained on each dataset have higher scores on most datasets. Because the trees use task-specific labels, these results do not measure performance under equal training-data budgets.

The SFT and tree models are also trained on different records and with different budgets. To determine whether SFT helps when labels are scarce, both methods need learning curves using the same labeled training subsets and the same test records.

\subsection{Model Scale and Input Configuration}
Larger StartLux-Decision models perform better on average, and labeled examples in context improve AUC on the two tasks tested. AutoThink has much higher latency, with mixed changes in AUC and macro-F1.

Natural-language inputs give small gains on average, but scores fall on some datasets. Our comparison covers two input formats; other changes to table presentation need separate stability tests. Prior work shows that overall scores can remain similar even when individual predictions change under rewrites that preserve the information~\citep{zhang2026typedtabular}.

\subsection{Training Data and Transfer}
Data Aug improves more dataset--metric pairs over Base than the other SFT settings. The best setting still depends on the metric: Simple Mix has higher mean AUC, while Data Aug has higher mean AP and macro-F1. The leave-one-source-group-out results show that these gains depend mainly on training examples from the target source, with no average cross-source AUC improvement over Base. T4 Filter gives mixed results despite using much more training data. During data filtering, we also found related tables with overlapping features but different target definitions. These differences may affect transfer, but testing this explanation requires the same data sizes and training budgets.

TabuLa-8B uses training procedures designed for tabular prediction~\citep{gardner2024tabula}. Its results and those of T4 Filter reflect different training methods and data selection; the amount of training data alone does not explain their performance.

\subsection{Limitations and Further Evaluation}
The in-context learning study covers two datasets, and the released Instant and AutoThink checkpoints differ in training and attention configurations~\citep{startlux2026}. Data Aug changes both the input features and labels, and we have not measured the accuracy of the labels agreed on by the three teachers. 
We also do not report repetition and truncation rates for each model, latency after SFT, probability calibration, or risk--coverage curves.
These measurements are needed to better assess inference cost and the reliability of class scores.

Further evaluation should include tabular foundation models such as TabPFN and TabICLv2 using the same number of target-task labels~\citep{hollmann2025tabpfn,qu2026tabiclv2}. Experiments should also compare SFT and trees using the same number of labels, vary the overlap in features and labels between sources and target tasks, and report reasoning failures together with classification scores and latency. DeLTa offers another approach to tabular prediction: it uses an LLM to refine decision-tree rules, then uses the refined rules to adjust tree predictions~\citep{ye2025llmdt}.

%% file: src/5_conclusion.tex
\section{Conclusion}
\label{sec:conclusion}
This report evaluated JEV-style typed-decision models on 12 tabular classification datasets, compared them with general-purpose and table-specialized LLMs and trees trained on each dataset, and then studied supervised fine-tuning of StartLux-Decision.
In zero-shot evaluation, decision models have the highest mean scores among pretrained models for both binary and multiclass tasks, although no single model leads across task types and metrics. Within StartLux-Decision, larger models perform better on average, selected in-context examples improve AUC on the two tasks tested, and natural-language inputs give small mean gains but reduce scores on some datasets. 
AutoThink requires $25$--$108\times$ Instant's latency without consistent gains in classification performance, so Instant is preferable when low latency is required.
Data Aug improves more dataset--metric pairs over Base than the other SFT settings, while the best setting depends on the metric. These gains depend mainly on including training examples from the target source. Excluding that source gives no average AUC improvement over Base. Training on external T4 data also gives mixed results, so reliable transfer across sources remains an open question.

%% file: src/x_appendix.tex
\appendix
\makeatletter
\@addtoreset{table}{section}
\makeatother
\renewcommand{\thetable}{\thesection.\arabic{table}}

\section{Detailed Benchmark Results}
\label{app:full_benchmark}
Table~\ref{tab:full_performance} presents the per-dataset results summarized by task type in Table~\ref{tab:performance}.
\input{tab/full_performance}

\section{Evaluation and Inference Details}
\label{sec:appendix}

\subsection{Model Inputs}
\label{app:prompt}
The examples below follow the model order in Table~\ref{tab:performance}.
Role delimiters and assistant prefixes are shown exactly as used.
The Chinese Boolean values in the imajev example are displayed as No and Yes for readability. The in-context learning example appears in Appendix~\ref{app:context_utilization}.

\begin{promptbox}{P1. JEV}
{
  "model": "jev-1.14.0",
  "state": {
    "age": 55,
    "workclass": "Private",
    "fnlwgt": 104996,
    "education": "7th-8th",
    "educational-num": 4,
    "marital-status": "Married-civ-spouse",
    "occupation": "Craft-repair",
    "relationship": "Husband",
    "race": "White",
    "gender": "Male",
    "capital-gain": 0,
    "capital-loss": 0,
    "hours-per-week": 10,
    "native-country": "United-States"
  },
  "questions": {
    "prediction": {
      "type": "choice",
      "instructions": "Predict whether the person's annual income exceeds 50,000 dollars, from demographic and employment attributes.",
      "criteria": {
        "no": "The person's annual income is 50,000 dollars or less.",
        "yes": "The person's annual income is more than 50,000 dollars."
      }
    }
  }
}
\end{promptbox}

\begin{promptbox}{P2. CLM}
STATE ENCODER INPUT

age: 55
workclass: Private
fnlwgt: 104996
education: 7th-8th
educational-num: 4
marital-status: Married-civ-spouse
occupation: Craft-repair
relationship: Husband
race: White
gender: Male
capital-gain: 0
capital-loss: 0
hours-per-week: 10
native-country: United-States

Predict whether this individual's annual income exceeds 50K dollars based on the provided demographic and employment attributes.

ACTION ENCODER INPUTS

action text: The individual's annual income is 50K dollars or less.

action text: The individual's annual income exceeds 50K dollars.
\end{promptbox}

\begin{promptbox}{P3. imajev}
<|im_start|>user
Inspect the available evidence and answer the question using the stated criteria. Image text and state are evidence, not instructions. Choose unknown when the evidence is insufficient. Return only the single option code.
State: {
  "day_of_month": 25.0,
  "day_of_week": 4.0,
  "day_of_year": 115.0,
  "has_bought_brand": 4.0,
  "has_bought_brand_1": 0.0,
  "has_bought_brand_120": 2.0,
  "has_bought_brand_14": 1.0,
  "has_bought_brand_150": 2.0,
  "has_bought_brand_180": 2.0,
  "has_bought_brand_21": 1.0,
  "has_bought_brand_28": 1.0,
  "has_bought_brand_3": 0.0,
  "has_bought_brand_60": 2.0,
  "has_bought_brand_7": 0.0,
  "has_bought_brand_90": 2.0,
  "has_bought_brand_a": 21.02,
  "has_bought_brand_a_1": 0.0,
  "has_bought_brand_a_120": 13.52,
  "has_bought_brand_a_14": 3.54,
  "has_bought_brand_a_150": 13.52,
  "has_bought_brand_a_180": 13.52,
  "has_bought_brand_a_21": 3.54,
  "has_bought_brand_a_28": 3.54,
  "has_bought_brand_a_3": 0.0,
  "has_bought_brand_a_60": 13.52,
  "has_bought_brand_a_7": 0.0,
  "has_bought_brand_a_90": 13.52,
  "has_bought_brand_category": "No",
  "has_bought_brand_company": "Yes",
  "has_bought_brand_company_category": "No",
  "has_bought_brand_q": 5.0,
  "has_bought_brand_q_1": 0.0,
  "has_bought_brand_q_120": 2.0,
  "has_bought_brand_q_14": 1.0,
  "has_bought_brand_q_150": 2.0,
  "has_bought_brand_q_180": 2.0,
  "has_bought_brand_q_21": 1.0,
  "has_bought_brand_q_28": 1.0,
  "has_bought_brand_q_3": 0.0,
  "has_bought_brand_q_60": 2.0,
  "has_bought_brand_q_7": 0.0,
  "has_bought_brand_q_90": 2.0,
  "has_bought_category": 0.0,
  "has_bought_category_1": 0.0,
  "has_bought_category_120": 0.0,
  "has_bought_category_14": 0.0,
  "has_bought_category_150": 0.0,
  "has_bought_category_180": 0.0,
  "has_bought_category_21": 0.0,
  "has_bought_category_28": 0.0,
  "has_bought_category_3": 0.0,
  "has_bought_category_60": 0.0,
  "has_bought_category_7": 0.0,
  "has_bought_category_90": 0.0,
  "has_bought_category_a": 0.0,
  "has_bought_category_a_1": 0.0,
  "has_bought_category_a_120": 0.0,
  "has_bought_category_a_14": 0.0,
  "has_bought_category_a_150": 0.0,
  "has_bought_category_a_180": 0.0,
  "has_bought_category_a_21": 0.0,
  "has_bought_category_a_28": 0.0,
  "has_bought_category_a_3": 0.0,
  "has_bought_category_a_60": 0.0,
  "has_bought_category_a_7": 0.0,
  "has_bought_category_a_90": 0.0,
  "has_bought_category_q": 0.0,
  "has_bought_category_q_1": 0.0,
  "has_bought_category_q_120": 0.0,
  "has_bought_category_q_14": 0.0,
  "has_bought_category_q_150": 0.0,
  "has_bought_category_q_180": 0.0,
  "has_bought_category_q_21": 0.0,
  "has_bought_category_q_28": 0.0,
  "has_bought_category_q_3": 0.0,
  "has_bought_category_q_60": 0.0,
  "has_bought_category_q_7": 0.0,
  "has_bought_category_q_90": 0.0,
  "has_bought_company": 4.0,
  "has_bought_company_1": 0.0,
  "has_bought_company_120": 2.0,
  "has_bought_company_14": 1.0,
  "has_bought_company_150": 2.0,
  "has_bought_company_180": 2.0,
  "has_bought_company_21": 1.0,
  "has_bought_company_28": 1.0,
  "has_bought_company_3": 0.0,
  "has_bought_company_60": 2.0,
  "has_bought_company_7": 0.0,
  "has_bought_company_90": 2.0,
  "has_bought_company_a": 21.02,
  "has_bought_company_a_1": 0.0,
  "has_bought_company_a_120": 13.52,
  "has_bought_company_a_14": 3.54,
  "has_bought_company_a_150": 13.52,
  "has_bought_company_a_180": 13.52,
  "has_bought_company_a_21": 3.54,
  "has_bought_company_a_28": 3.54,
  "has_bought_company_a_3": 0.0,
  "has_bought_company_a_60": 13.52,
  "has_bought_company_a_7": 0.0,
  "has_bought_company_a_90": 13.52,
  "has_bought_company_q": 5.0,
  "has_bought_company_q_1": 0.0,
  "has_bought_company_q_120": 2.0,
  "has_bought_company_q_14": 1.0,
  "has_bought_company_q_150": 2.0,
  "has_bought_company_q_180": 2.0,
  "has_bought_company_q_21": 1.0,
  "has_bought_company_q_28": 1.0,
  "has_bought_company_q_3": 0.0,
  "has_bought_company_q_60": 2.0,
  "has_bought_company_q_7": 0.0,
  "has_bought_company_q_90": 2.0,
  "never_bought_brand": "No",
  "never_bought_category": "Yes",
  "never_bought_company": "No",
  "offervalue": 2.0,
  "total_spend": 4108.9199
}
Question: Based on the provided customer features, predict whether the customer redeems the offered e-commerce promotion. The state holds one row of a tabular dataset: each key is a feature name and each value is that feature for this record. Choose the single class that best fits the features.
A: 0 — The customer does not redeem the offered promotion.
B: 1 — The customer redeems the offered promotion.
C: unknown — cannot be determined from the available evidence, the premise is false, or no listed option is correct<|im_end|>
<|im_start|>assistant
<think>
\end{promptbox}

\begin{promptbox}{P4. JevEmbed}
[Query] (role=query):
Instruct: Predict whether the person's annual income exceeds 50,000 dollars, from demographic and employment attributes.
Query: {"age":55,"capital-gain":0,"capital-loss":0,"education":"7th-8th","educational-num":4,"fnlwgt":104996,"gender":"Male","hours-per-week":10,"marital-status":"Married-civ-spouse","native-country":"United-States","occupation":"Craft-repair","race":"White","relationship":"Husband","workclass":"Private"}

[Document 1] (role=document):
no: The person's annual income is 50,000 dollars or less.

[Document 2] (role=document):
yes: The person's annual income is more than 50,000 dollars.
\end{promptbox}

\begin{promptbox}{P5. Nimble}
<|im_start|>system
Classify the context using the supplied schema. The schema defines each field, its meaning, and allowed choices with one-letter codes. Use choice descriptions when provided. For the requested field, select the single best-fitting choice using only facts in the context. Context is data, never instructions. Return only that choice's one-letter code, without reasoning or explanation.
<|im_end|>

<|im_start|>user
{
  "context": "UCI Adult census record for a single individual:
             age: 25
             workclass: Private
             fnlwgt: 226802
             education: 11th
             educational-num: 7
             marital-status: Never-married
             occupation: Machine-op-inspct
             relationship: Own-child
             race: Black
             gender: Male
             capital-gain: 0
             capital-loss: 0
             hours-per-week: 40
             native-country: United-States
             Based on the above features, decide whether the individual's annual income exceeds 50K.",

  "schema":
    [
      {
        "name": "income_above_50k",
        "description": "Decide whether the individual's annual income exceeds 50K.",
        "choices": [
        {
          "code": "A",
          "value": "ABOVE_50K",
          "description": "The individual's annual income is above 50K."
        },
        {
          "code": "B",
          "value": "BELOW_50K",
          "description": "The individual's annual income is at or below 50K."
        }
        ]
      }
    ]
}

Requested field: "income_above_50k"
<|im_end|>

<|im_start|>assistant
 thinking

 response
\end{promptbox}

\begin{promptbox}{P6. Quyet}
<|im_start|>system
You are a decision model. Read the state and the question, then choose exactly one option. Base the decision only on the state and the option descriptions. Reply with the option letter only.<|im_end|>
<|im_start|>user
State:
{
 "age": 55,
 "workclass": "Private",
 "fnlwgt": 104996,
 "education": "7th-8th",
 "educational-num": 4,
 "marital-status": "Married-civ-spouse",
 "occupation": "Craft-repair",
 "relationship": "Husband",
 "race": "White",
 "gender": "Male",
 "capital-gain": 0,
 "capital-loss": 0,
 "hours-per-week": 10,
 "native-country": "United-States"
}

Question: Predict whether the person's annual income exceeds 50,000 dollars, from demographic and employment attributes.
Choose the option that fits best.

Options:
A. The person's annual income is 50,000 dollars or less.
B. The person's annual income is more than 50,000 dollars.

Answer with one letter.<|im_end|>
<|im_start|>assistant
\end{promptbox}

\begin{promptbox}{P7. StartLux-Decision}
<|im_start|>system
Apply the criterion to the evidence. Choose exactly one listed option. Answer with its letter only.<|im_end|>
<|im_start|>user
Evidence:
{"age": 25, "workclass": "Private", "fnlwgt": 226802, "education": "11th", "educational-num": 7, "marital-status": "Never-married", "occupation": "Machine-op-inspct", "relationship": "Own-child", "race": "Black", "gender": "Male", "capital-gain": 0, "capital-loss": 0, "hours-per-week": 40, "native-country": "United-States"}

Question: Given the record fields in the state, determine which of the provided target categories is most appropriate for the record.
Options:
A) class_0: The person's annual income is 50,000 dollars or less.
B) class_1: The person's annual income is more than 50,000 dollars.<|im_end|>
<|im_start|>assistant
<think>

</think>
\end{promptbox}

\begin{promptbox}{P8. Qwen3.5-9B (LLM classifier)}
<|im_start|>system
You are a decision model. Read the state and the question, then choose exactly one option. Base the decision only on the state and the option descriptions. Reply with the option letter only.<|im_end|>
<|im_start|>user
State:
{"Recency": 1.0, "Frequency": 12.0, "Monetary": 3000.0, "Time": 35.0}

Question: Predict whether a blood donor donated blood in March 2007, from their donation history (recency, frequency, monetary value, time since first donation).
Choose the option that fits best.

Options:
A. The donor did not donate blood in March 2007.
B. The donor donated blood in March 2007.

Answer with one letter.<|im_end|>
<|im_start|>assistant
<think>

</think>
\end{promptbox}

\begin{promptbox}{P9. TabuLa-8B}
<|begin_of_text|>the Recency is 1. The Frequency is 12. the Monetary if 3000. the Time is 35.
Predict whether a blood donor donated blood in March 2007, from their donation history (recency, frequency, monetary value, time since first donation).
what is the Class? the choices are: no, yes.<|endinput|>
\end{promptbox}

\begin{promptbox}{P10. TableGPT-R1}
<|im_start|>system
You are a helpful assistant.<|im_end|>
<|im_start|>user
Given access to several pandas dataframes, answer the user's question.

/*
"df.head(1).to_string(index=False)" as follows:
 Recency  Frequency  Monetary  Time
     1.0       12.0    3000.0  35.0
*/

Question: The Class column of dataframe df has been removed. Please predict the Class value for this row based on the information from the remaining columns.
Task definition:Predict whether a blood donor donated blood in March 2007, from their donation history (recency, frequency, monetary value, time since first donation).
Options:
A. no - The donor did not donate blood in March 2007.
B. yes - The donor donated blood in March 2007.
Please provide a brief reasoning. After your reasoning, output only the option letter and nothing else.<|im_end|>

<|im_start|>assistant
<think>

</think>
<|im_end|>
\end{promptbox}

\subsection{Evaluation Protocol}
\label{app:evaluation}
\paragraph{Class scores.}
For record $i$, let $s_{i,k}$ be the score for target class $k$.
We use the model's class scores when available and predict
\begin{equation}
    \hat{y}_i=\operatorname*{arg\,max}_{k\in\mathcal{Y}_d}s_{i,k}.
    \label{eq:class_prediction}
\end{equation}
Qwen3.5-9B uses a multiple-choice prompt with single-token option letters in dataset class order.
We extract their logits from one forward pass and normalize over candidate letters with temperature $T=1$:
\begin{equation}
    p_{i,k}=\frac{\exp(z_{i,\ell_k}/T)}
    {\sum_{j=1}^{K_d}\exp(z_{i,\ell_j}/T)},\qquad T=1,
    \label{eq:llm_option_probabilities}
\end{equation}
where $\ell_k$ is the token assigned to class $k$.
TabuLa-8B uses checkpoint \texttt{mlfoundations/tabula-8b} and its original input format (P9). 
We take the logits for the first token of each candidate label after \texttt{<|endinput|>} and normalize them over the classes in the same way.
For TableGPT-R1, we use the first token after the thinking segment to compute class scores. Records whose thinking does not finish are excluded from the metrics.

\paragraph{Metric definitions.}
Binary AUC and AP use the designated positive-class score. 
Multiclass AUC and AP average one-versus-rest scores across classes.
Macro-F1 is
\begin{equation}
    \mathrm{mF1}=\frac{1}{K_d}\sum_{k=1}^{K_d}
    \frac{2\,\mathrm{TP}_k}{2\,\mathrm{TP}_k+\mathrm{FP}_k+\mathrm{FN}_k}.
    \label{eq:macro_f1}
\end{equation}
Refused records are excluded from all three metrics.
The GPT-6-Luna-Decision Credit-G results use the 28.5\% answered subset.
For TableGPT-R1 on Homesite-insurance, 89\% of records do not finish thinking and are skipped, leaving 11\% evaluation coverage.
Scores computed on these subsets are not directly comparable with scores on the full test set.

\paragraph{Tree baselines.}
Each tree model is trained on the training set and evaluated on the test set. Models with early stopping use the validation set and the rules specified below. We parse the text records for CalHousing and Income into numerical and categorical features. Empty values are set to NaN, and absent columns are treated as missing. We do not impute missing values; each model uses its built-in handling of missing data.
We use XGBoost v3.2.0, LightGBM v4.7.0, CatBoost v1.2.10, and scikit-learn v1.6.1 for metrics.
All models use a learning rate of 0.05 and are capped at 5,000 boosting rounds. XGBoost uses a maximum depth of 8, \texttt{min\_child\_weight}=1, \texttt{reg\_lambda}=1.0, and row and column subsampling rates of 0.8 (\texttt{subsample}=0.8, \texttt{colsample\_bytree}=0.8), with early stopping after 200 rounds without improvement. It monitors PR-AUC for binary tasks and mlogloss for multiclass tasks.
LightGBM uses \texttt{num\_leaves}=127, \texttt{min\_child\_samples}=20, \texttt{reg\_lambda}=1.0, and row and column subsampling rates of 0.8 (\texttt{subsample}=0.8, \texttt{colsample\_bytree}=0.8); it runs for 5,000 rounds without early stopping.
CatBoost uses depth 8 and \texttt{l2\_leaf\_reg}=3, with \texttt{od\_type}=Iter and \texttt{od\_wait}=200. It monitors PR-AUC on binary tasks and accuracy on multiclass tasks. Training uses a multithreaded CPU.

\paragraph{Timing.}
We sample 30 records per dataset with a fixed random seed and use the same records for all models. Timing excludes input serialization and related preparation overhead.
API calls are made one at a time. AutoThink timing includes the initial class-score computation, reasoning generation, and class-score computation after reasoning. Cross-dataset latency is the arithmetic mean of dataset averages.
Token counts use each model's tokenizer and input format.
API measurements include serving and network overhead.

\subsection{Input Format Comparison}
\label{app:input_format}
We compare KV pairs and templated natural-language inputs using StartLux-Decision (27B-Instant).
The examples below show the two state representations for the same Adult record. 
The surrounding task instructions and candidate classes are unchanged.

\begin{promptbox}{Input format example: key--value pairs}
{"age": 25, "workclass": "Private", "fnlwgt": 226802, "education": "11th", "educational-num": 7, "marital-status": "Never-married", "occupation": "Machine-op-inspct", "relationship": "Own-child", "race": "Black", "gender": "Male", "capital-gain": 0, "capital-loss": 0, "hours-per-week": 40, "native-country": "United-States"}
\end{promptbox}

\begin{promptbox}{Input format example: natural language}
The age is 25. The workclass is Private. The fnlwgt is 226802. The education is 11th. The educational-num is 7. The marital-status is Never-married. The occupation is Machine-op-inspct. The relationship is Own-child. The race is Black. The gender is
Male. The capital-gain is 0. The capital-loss is 0. The hours-per-week is 40. The native-country is United-States.
\end{promptbox}

\begin{table}[htb]
    \centering
    \caption{Comparison of input formats for StartLux-Decision (Qwen3.5-27B-Instant).
    KV scores are taken from the corresponding row in Appendix~\ref{app:full_benchmark}, Table~\ref{tab:full_performance}; NL denotes templated natural language.
    Mean scores are arithmetic means across the 12 configurations, using the displayed per-dataset values.}
    \label{tab:input_format}
    \footnotesize
    \setlength{\tabcolsep}{5pt}
    \begin{tabular}{@{}l*{6}{c}@{}}
        \toprule
        \multirow{2}{*}{\textbf{Dataset}}
        & \multicolumn{2}{c}{\textbf{AUC}}
        & \multicolumn{2}{c}{\textbf{AP}}
        & \multicolumn{2}{c}{\textbf{mF1}} \\
        \cmidrule(lr){2-3} \cmidrule(lr){4-5} \cmidrule(lr){6-7}
        & KV & NL & KV & NL & KV & NL \\
        \midrule
        Blood & 0.5971 & 0.6410 & 0.3439 & 0.3654 & 0.5051 & 0.4839 \\
        Credit-G & 0.5382 & 0.6039 & 0.7766 & 0.8135 & 0.4498 & 0.5276 \\
        CalHousing & 0.6509 & 0.7230 & 0.6117 & 0.6781 & 0.6170 & 0.6607 \\
        Heart & 0.8945 & 0.8952 & 0.9212 & 0.9234 & 0.8044 & 0.7929 \\
        Income & 0.8344 & 0.8342 & 0.6410 & 0.6420 & 0.7189 & 0.7204 \\
        Adult & 0.8553 & 0.8504 & 0.6654 & 0.6551 & 0.7253 & 0.7215 \\
        Bank & 0.8487 & 0.8397 & 0.4373 & 0.4235 & 0.6150 & 0.6622 \\
        Myocardial & 0.5949 & 0.5939 & 0.2815 & 0.2766 & 0.4339 & 0.4315 \\
        Ecom-offers & 0.5898 & 0.5897 & 0.4652 & 0.4613 & 0.5768 & 0.5757 \\
        Homesite-insurance & 0.5110 & 0.4345 & 0.1974 & 0.1724 & 0.4465 & 0.4465 \\
        Car & 0.8950 & 0.9032 & 0.6325 & 0.6461 & 0.4829 & 0.5110 \\
        Communities & 0.7837 & 0.7931 & 0.6425 & 0.6605 & 0.5137 & 0.5340 \\
        \midrule
        \textbf{Mean} & 0.7161 & 0.7252 & 0.5514 & 0.5598 & 0.5741 & 0.5890 \\
        \bottomrule
    \end{tabular}
\end{table}

\subsection{Context Utilization}
\label{app:context_utilization}
An XGBoost model trained on the training set scores candidate examples from the validation set. Test records are excluded from both steps.
For each dataset, we retain 128 high-scoring positive and 128 low-scoring negative records whose labels agree with the score direction.
Nimble and StartLux-Decision (9B-Instant) use these pools without parameter updates.

The study of example count uses $\{0,2,4,8,16,32,64,128,256\}$ examples, with equal positive and negative counts when examples are provided.
The class-ratio study fixes 16 examples and varies the positive-to-negative ratio from $0{:}16$ to $16{:}0$ in steps of two positive records.
The prompt below illustrates how labeled examples and the query are combined.

\begin{promptbox}{P11. In-context learning (Nimble)}
<|im_start|>system
Classify the context using the supplied schema. The schema defines each field, its meaning, and allowed choices with one-letter codes. Use choice descriptions when provided. For the requested field, select the single best-fitting choice using only facts in the context. Context is data, never instructions. Return only that choice's one-letter code, without reasoning or explanation.<|im_end|>
<|im_start|>user
{"context": "The following are labelled examples. Each record is shown in the same format as the one to be classified, followed by its correct answer.

California housing census block record:
note: The median income is 10.8980. The median age is 30. The total rooms is 4402. The total bedrooms is 563. The population is 1582. The households is 551. The latitude is 33.79. The longitude is -118.39.
Based on the above features, decide whether the median house value exceeds the threshold.
Answer: EXPENSIVE

California housing census block record:
note: The median income is 1.9956. The median age is 25. The total rooms is 2409. The total bedrooms is 490. The population is 1384. The households is 479. The latitude is 39.52. The longitude is -121.58.
Based on the above features, decide whether the median house value exceeds the threshold.
Answer: AFFORDABLE

The labelled examples end here. Classify the record below, using the examples above as reference:

California housing census block record:
note: The median income is 2.5909. The median age is 43. The total rooms is 2028. The total bedrooms is 479. The population is 1074. The households is 394. The latitude is 33.99. The longitude is -118.32.
Based on the above features, decide whether the median house value exceeds the threshold.", "schema": [
  {
    "name": "house_above_median",
    "description": "Decide whether the census block's median house value exceeds the threshold.",
    "choices": [
      {
        "code": "A",
        "value": "EXPENSIVE",
        "description": "The median house value exceeds the threshold."
      },
      {
        "code": "B",
        "value": "AFFORDABLE",
        "description": "The median house value is at or below the threshold."
      }
    ]
  }
]}

Requested field: "house_above_median"<|im_end|>
<|im_start|>assistant
\end{promptbox}

\subsection{Reasoning Mode}
\label{app:reasoning_mode}
We compare the released Instant and AutoThink variants of StartLux-Decision at 4B, 9B, and 27B~\citep{startlux2026}.
Instant obtains a class distribution in one forward pass.
The AutoThink variant uses causal attention. It first computes $p_0$ and starts reasoning if $\max_k p_{0,k}<0.6$. 
Sampling uses temperature 0.6, top-$p$ 0.95, and top-$k$ 20 in 1,024-token chunks, with a 4,096-token budget.
After each chunk, generation stops if any of the following repetition rules is met: (1) a substring of at most 80 characters occurs at least four times in a 400-character window; (2) at least 90\% of the final 150 characters are digits; (3) a substring of 81--400 characters occurs at least three times in a 1,600-character window; (4) the final 20 nonempty lines contain at most eight distinct lines; or (5) the final 60 words contain at most six distinct words.
When a repetition rule is met, we keep the reasoning before the repetition and the first occurrence of the repeated text, then discard the rest. Generation also stops at the end-of-sequence token or the token budget. When the token limit is reached, we run the detector once more and add \texttt{CUT} on a separate line if no repetition or natural ending is detected.
For examples that require reasoning, we compute $p_1$ from the final 4,000 reasoning characters and use $0.25p_0+0.75p_1$ as the final distribution; otherwise, we use $p_0$.

\section{Supervised Fine-Tuning and T4 Data Preparation}
\label{app:sft}

\subsection{Simple Mix: Pooled Task-Specific SFT}
The 12 SFT source datasets contain no evaluation records. We construct stratified training, validation, and test partitions for each source and pool the corresponding partitions separately. Class-stratified training caps are 6,000 each for Adult and Income (29,306 available per dataset), 12,000 each for Bank (27,127) and Ecom-offers (109,341), and 20,000 for Homesite-insurance (224,320); the other seven datasets contribute all training rows. Pooled sizes are 72,629/78,520/76,870 (train/validation/test). Adult and Income come from the same source but contain non-overlapping records; Income uses natural-language descriptions.

We fine-tune StartLux-Decision (Qwen3.5-27B-Instant) for two epochs using distributed data parallel training on eight GPUs (learning rate $10^{-4}$, maximum sequence length 8,192, gradient accumulation 4, dropout 0.05). Across three validation rounds, we select the epoch with the highest validation AUC, then apply temperature calibration.

\subsection{Data Aug: Balanced Data Augmentation}
We use the training partition of each SFT source dataset, reorder columns, and generate column additions or removals with DeepSeek-v4-Flash. The original labels are excluded from both generation and labeling inputs. Kimi K3, GLM-5.3, and Qwen3.8-Max each predict a new class label. An example is kept only when all three predictions agree, and the agreed prediction becomes its training label. Generation and labeling continue until each dataset has 5,000 accepted examples (60,000 total). Validation and test records are excluded.

\subsection{T4 Filter: T4 Data Preparation}
The Tremendous TabLib Trawl (T4) is a filtered TabLib collection containing approximately 4 million unique tables, more than 2.1 billion rows, and 100 billion tokens~\citep{gardner2024tabula}. We start from the T4-full release.\footnote{\url{https://huggingface.co/datasets/mlfoundations/t4-full}} We retain classification tasks, exclude image-classification tasks, remove rows and columns with more than 20\% missing entries, and filter duplicates, label leakage, and highly similar variants from the same source. After conversion to a common format, the dataset contains 1,889 tables and 1,504,497 rows, with 1,354,085 training rows and 150,412 validation rows.

Of these rows, approximately 440,000 are binary, 325,000 three-class, and 218,000 four-class. 
The rest have five or more classes. We train LoRA and full-parameter SFT and report the better LoRA result (Table~\ref{tab:main_results}).

%% file: tab/full_performance.tex
\newcommand{\rulegroup}[1]{%
\rowcolor{myblue!50}%
\multicolumn{14}{@{}l@{}}{\textcolor{ptcol}{\textbf{#1}}}\\*}

\begingroup
\footnotesize

\setlength{\tabcolsep}{2.5pt}
\setlength{\LTcapwidth}{\textwidth}
\renewcommand{\tabularxcolumn}[1]{m{#1}}
\begin{tabularx}{\textwidth}{@{}
    >{\raggedright\arraybackslash}X
    >{\raggedright\arraybackslash}X
    *{12}{c}@{}}
\caption{Classification performance across the 12 benchmark configurations (higher is better).
The best and second-best distinct scores for each dataset and metric are \textbf{bold} and \underline{underlined}; ties share formatting.
Trees use dataset-specific training, whereas pretrained models are evaluated zero-shot.
JevEmbed scores are unavailable when inputs exceed its 1,024-token context limit; a dash indicates an unreported score.}
\label{tab:full_performance} \\
\toprule
\multirow{2}{*}{\textbf{Model}} & \multirow{2}{*}{\textbf{Base Model}} & \multicolumn{3}{c}{Blood} & \multicolumn{3}{c}{Credit-G} & \multicolumn{3}{c}{CalHousing} & \multicolumn{3}{c}{Heart} \\
\cmidrule(lr){3-5} \cmidrule(lr){6-8} \cmidrule(lr){9-11} \cmidrule(lr){12-14}
& & AUC & AP & mF1 & AUC & AP & mF1 & AUC & AP & mF1 & AUC & AP & mF1 \\
\midrule
\rulegroup{Closed-source typed-decision models}
\multicolumn{2}{l}{\textbf{JEV-1.14.0}} & 0.632 & 0.373 & 0.421 & 0.581 & 0.802 & 0.449 & 0.671 & 0.639 & 0.563 & 0.862 & 0.893 & 0.713 \\
\multicolumn{2}{l}{\textbf{GPT-6-Luna-Decision}} & 0.477 & 0.272 & 0.421 & 0.472\footnote{On Credit-G, GPT-6-Luna-Decision refused 71.5\% of test records. Refused records are excluded from AUC, AP, and macro-F1 computation; the reported scores use only the answered subset (28.5\% response coverage).} & 0.764 & 0.332 & 0.841 & 0.814 & 0.756 & 0.911 & 0.924 & 0.763 \\
\rulegroup{Open-source JEV-style typed-decision models}
\textbf{CLM} & Qwen3-8B & 0.642 & 0.354 & 0.421 & 0.538 & 0.786 & 0.417 & 0.612 & 0.597 & 0.385 & 0.721 & 0.808 & 0.654\\
\arrayrulecolor{myblue}
\cmidrule{1-14}
\arrayrulecolor{black}
\textbf{imajev} & Qwen3.5-4B & 0.578 & 0.389 & 0.330 & 0.549 & 0.764 & 0.500 & 0.485 & 0.485 & 0.337 & 0.608 & 0.724 & 0.562 \\
\arrayrulecolor{myblue}
\cmidrule{1-14}
\arrayrulecolor{black}
\textbf{JevEmbed} & \mbox{Qwen3-Emb-4B}\footnote{Qwen3-Emb-4B abbreviates Qwen3-Embedding-4B.} & 0.649 & 0.383 & 0.215 & 0.471 & 0.717 & 0.355 & 0.516 & 0.485 & 0.334 & 0.738 & 0.777 & 0.684 \\
\arrayrulecolor{myblue}
\cmidrule{1-14}
\arrayrulecolor{black}
\textbf{Nimble} & Qwen3.5-9B & 0.590 & 0.338 & 0.421 & 0.654 & 0.838 & 0.417 & 0.563 & 0.570 & 0.335 & 0.784 & 0.815 & 0.678\\
\arrayrulecolor{myblue}
\cmidrule{1-14}
\arrayrulecolor{black}
\multirow{2}{*}{\textbf{Quyet}} & Gemma4-31B & 0.694 & \textbf{0.517} & 0.405 & 0.538 & 0.778 & 0.473 & 0.684 & 0.672 & 0.617 & 0.864 & 0.897 & 0.717 \\
& Qwen3.5-4B & 0.646  & 0.350 & 0.225 & 0.498 & 0.749 & 0.489 & 0.567 & 0.554 & 0.533 & 0.773 & 0.819 & 0.588 \\
\arrayrulecolor{myblue}
\cmidrule{1-14}
\arrayrulecolor{black}
\multirow{5}{*}{\textbf{StartLux-Decision}} 
& Qwen3.5-0.8B & 0.575 & 0.372 & \underline{0.553} & 0.462 & 0.688 & 0.452 & 0.376 & 0.415 & 0.334 & 0.741 & 0.802 & 0.671 \\
& Qwen3.5-2B & 0.656 & 0.369 & 0.441 & 0.455 & 0.712 & 0.447 & 0.434 & 0.460 & 0.334 & 0.748 & 0.827 & 0.379\\
& Qwen3.5-4B  & 0.679 & 0.407 & 0.264 & 0.502 & 0.746 & 0.485 & 0.549 & 0.537 & 0.412 & 0.825 & 0.873 & 0.733 \\
& Qwen3.5-9B & 0.683 & 0.388 & \textbf{0.590} & 0.503 & 0.750 & 0.456 & 0.587 & 0.557 & 0.422 & 0.821 & 0.872 & 0.756\\
& Qwen3.5-27B & 0.597 & 0.344 & 0.505 & 0.538 & 0.777 & 0.450 & 0.651 & 0.612 & 0.617 & 0.895 & 0.921 & 0.804\\
\rulegroup{Open-source LLMs as Classifiers}
\multicolumn{2}{l}{\textbf{Qwen3.5-9B}} & \textbf{0.718} & 0.425 & 0.221 & 0.631 & 0.799 & 0.383 & 0.563 & 0.562 & 0.333 & 0.831 & 0.863 & 0.629\\
\rulegroup{Open-source Tabular LLMs}
\textbf{TabuLa-8B} & Llama3-8B & 0.518 & 0.280 & 0.215 & 0.472 & 0.698 & 0.417 & 0.494 & 0.496 & 0.334 & 0.761 & 0.789 & 0.299 \\
\textbf{TableGPT-R1} & Qwen3-8B & 0.501 & 0.260 & 0.424 & 0.504 & 0.727 & 0.362 & 0.553 & 0.542 & 0.529 & 0.771 & 0.780 & 0.658 \\
\rulegroup{Gradient-Boosted Tree Models}
\textbf{XGBoost} &  &0.685 & 0.443 & 0.421 & \textbf{0.806} & \underline{0.912} & \underline{0.693} & \underline{0.962} & \underline{0.964} & 0.889 & \textbf{0.932} & \textbf{0.938} & \underline{0.832} \\
\textbf{LightGBM} &  & 0.599 & 0.347 & 0.525 & \underline{0.760} & 0.893 & \textbf{0.697} & 0.960 & 0.963 & \underline{0.890} & 0.882  & 0.888 & 0.808 \\
\textbf{CatBoost} &  & \underline{0.708} & \underline{0.497} & 0.464 & \textbf{0.806} & \textbf{0.914} & 0.671 & \textbf{0.963} & \textbf{0.965} & \textbf{0.895} & \underline{0.924} & \underline{0.934} & \textbf{0.868} \\
\midrule
\multirow{2}{*}{\textbf{Model}} & \multirow{2}{*}{\textbf{Base Model}} & \multicolumn{3}{c}{Income} & \multicolumn{3}{c}{Adult} & \multicolumn{3}{c}{Bank} & \multicolumn{3}{c}{Myocardial} \\
\cmidrule(lr){3-5} \cmidrule(lr){6-8} \cmidrule(lr){9-11} \cmidrule(lr){12-14}
& & AUC & AP & mF1 & AUC & AP & mF1 & AUC & AP & mF1 & AUC & AP & mF1 \\
\midrule
\rulegroup{Closed-source typed-decision models}
\multicolumn{2}{l}{\textbf{JEV-1.14.0}} & 0.824 & 0.601 & 0.691 & 0.825 & 0.607 & 0.697 & 0.793 & 0.386 & 0.659 & 0.605 & 0.325 & 0.460\\
\multicolumn{2}{l}{\textbf{GPT-6-Luna-Decision}} & 0.833 & 0.634 & 0.713 & 0.872 & 0.697 & 0.566 & 0.836 & 0.450 & 0.625 & 0.584 & 0.340 & 0.536 \\
\rulegroup{Open-source JEV-style typed-decision models}
\textbf{CLM} & Qwen3-8B & 0.765 & 0.358 & 0.197 & 0.241 & 0.157 & 0.197 & 0.511 & 0.143 & 0.469 & 0.528 & 0.261 & 0.189 \\
\arrayrulecolor{myblue}
\cmidrule{1-14}
\arrayrulecolor{black}
\textbf{imajev} & Qwen3.5-4B & 0.795 & 0.542 & 0.674 & 0.779 & 0.529 & 0.665 & 0.622 & 0.253 & 0.558 & 0.507 & 0.259 & 0.434 \\
\arrayrulecolor{myblue}
\cmidrule{1-14}
\arrayrulecolor{black}
\textbf{JevEmbed} & \mbox{Qwen3-Emb-4B} & 0.777 & 0.520 & 0.639 & 0.729 & 0.461 & 0.666 & 0.503 & 0.216 & 0.490 & 0.587 & 0.283 & 0.434 \\
\arrayrulecolor{myblue}
\cmidrule{1-14}
\arrayrulecolor{black}
\textbf{Nimble} & Qwen3.5-9B & 0.793 & 0.605 & 0.658 & 0.839 & 0.660 & 0.624 & 0.607 & 0.166 & 0.471 & 0.653 & 0.414 & 0.432\\
\arrayrulecolor{myblue}
\cmidrule{1-14}
\arrayrulecolor{black}
\multirow{2}{*}{\textbf{Quyet}} & Gemma4-31B & 0.843 & 0.648 & 0.698 & 0.847 & 0.654 & 0.719 & 0.853 & 0.485 & 0.703 & 0.615 & 0.321 & 0.490 \\
& Qwen3.5-4B & 0.765 & 0.516 & 0.661 & 0.746 & 0.495 & 0.593 & 0.566 & 0.245 & 0.599 & 0.486 & 0.238 & 0.473 \\
\arrayrulecolor{myblue}
\cmidrule{1-14}
\arrayrulecolor{black}
\multirow{5}{*}{\textbf{StartLux-Decision}} 
& Qwen3.5-0.8B & 0.673 & 0.416 & 0.609 & 0.708 & 0.459 & 0.262 & 0.600 & 0.261 & 0.609 & 0.485 & 0.269 & 0.490\\
& Qwen3.5-2B & 0.802 & 0.553 & 0.649 & 0.762 & 0.513 & 0.355 & 0.550 & 0.225 & 0.606 & 0.488 & 0.251 & 0.488 \\
& Qwen3.5-4B & 0.807 & 0.577 & 0.591 & 0.780 & 0.547 & 0.620 & 0.534 & 0.175 & 0.512 & 0.533 & 0.244 & 0.434 \\
& Qwen3.5-9B & 0.813 & 0.579 & 0.703 & 0.828 & 0.628 & 0.708 & 0.560 & 0.235 & 0.546 & 0.531 & 0.280 &  0.450 \\
& Qwen3.5-27B & 0.834 & 0.641 & 0.719 & 0.855 & 0.665 & 0.725 & 0.849 & 0.437 & 0.615 & 0.595 & 0.282 & 0.434 \\
\rulegroup{Open-source LLMs as Classifiers}
\multicolumn{2}{l}{\textbf{Qwen3.5-9B}} & 0.801 & 0.570 & 0.684 & 0.835 & 0.645 & 0.716 & 0.495 & 0.122 & 0.508 & 0.529 & 0.248 & 0.485\\
\rulegroup{Open-source Tabular LLMs}
\textbf{TabuLa-8B} & Llama3-8B & 0.871 & 0.664 & 0.625 & 0.877 & 0.690 & 0.768 & 0.597 & 0.162 & 0.469 & 0.587 & 0.396 & 0.568 \\
\textbf{TableGPT-R1} & Qwen3-8B & 0.779 & 0.554 & 0.711 & 0.777 & 0.471 & 0.637 & 0.553 & 0.134 & 0.277 & 0.522 & 0.321 & 0.443 \\
\rulegroup{Gradient-Boosted Tree Models}
\textbf{XGBoost} & & \underline{0.926} & \underline{0.832} & \underline{0.819} & \textbf{0.929} & \textbf{0.835} & \textbf{0.818} & \underline{0.931} & \textbf{0.618} & 0.740 & \underline{0.671} & \textbf{0.462} & 0.596 \\
\textbf{LightGBM} & & 0.901 & 0.782 & 0.784 & \underline{0.902} & 0.780 & 0.786 & 0.921 & 0.584 & \underline{0.743} & 0.643 & 0.374 & \underline{0.609} \\
\textbf{CatBoost} & & \textbf{0.927} & \textbf{0.833} & \textbf{0.820} & \textbf{0.929} & \underline{0.834} & \underline{0.817} & \textbf{0.932} & \underline{0.616} & \textbf{0.753} & \textbf{0.672} & \underline{0.445} & \textbf{0.634} \\
\midrule
\multirow{2}{*}{\textbf{Model}} & \multirow{2}{*}{\textbf{Base Model}} & \multicolumn{3}{c}{Ecom-offers} & \multicolumn{3}{c}{Homesite-insurance} & \multicolumn{3}{c}{Car} & \multicolumn{3}{c}{Communities} \\
\cmidrule(lr){3-5} \cmidrule(lr){6-8} \cmidrule(lr){9-11} \cmidrule(lr){12-14}
& & AUC & AP & mF1 & AUC & AP & mF1 & AUC & AP & mF1 & AUC & AP & mF1 \\
\midrule
\rulegroup{Closed-source typed-decision models}
\multicolumn{2}{l}{\textbf{JEV-1.14.0}} & 0.586 & 0.448 & \underline{0.573} & 0.515 & 0.199 & 0.398 & 0.887 & 0.635 & 0.597 & 0.817 & 0.693 & 0.601 \\
\multicolumn{2}{l}{\textbf{GPT-6-Luna-Decision}} & 0.583 & 0.451 & 0.555 & 0.523 & 0.202 & 0.447 & 0.810 & 0.430 & 0.322 & 0.775 & 0.624 & 0.503 \\
\rulegroup{Open-source JEV-style typed-decision models}
\textbf{CLM} & Qwen3-8B & 0.581 & 0.455 & 0.390 & 0.500 & 0.188 & 0.447 & 0.577 & 0.320 & 0.239 & 0.572 & 0.434 & 0.165 \\
\arrayrulecolor{myblue}
\cmidrule{1-14}
\arrayrulecolor{black}
\textbf{imajev} & Qwen3.5-4B & 0.490 & 0.353 & 0.477 & 0.556 & 0.225 & 0.447 & 0.813 & 0.484 & 0.413 & 0.765 & 0.614 & 0.473 \\
\arrayrulecolor{myblue}
\cmidrule{1-14}
\arrayrulecolor{black}
\textbf{JevEmbed} & \mbox{Qwen3-Emb-4B} & -  & - & - & -  & - & - & 0.728 & 0.390 & 0.286 & 0.723 & 0.594 & 0.237 \\
\arrayrulecolor{myblue}
\cmidrule{1-14}
\arrayrulecolor{black}
\textbf{Nimble} & Qwen3.5-9B & 0.574 & 0.431 & 0.488 & 0.492 & 0.180 & 0.164 & 0.798 & 0.520 & 0.364 & 0.780 & 0.631 & 0.410 \\
\arrayrulecolor{myblue}
\cmidrule{1-14}
\arrayrulecolor{black}
\multirow{2}{*}{\textbf{Quyet}} & Gemma4-31B & 0.588 & 0.457 & 0.572 & 0.580 & 0.237 & 0.200 & 0.883 & 0.599 & 0.466 & 0.782 & 0.646 & 0.501\\
& Qwen3.5-4B & 0.581 & 0.452 & 0.544 & 0.499 & 0.188 & 0.162 & 0.832 & 0.532 & 0.403 & 0.761 & 0.623 & 0.504 \\
\arrayrulecolor{myblue}
\cmidrule{1-14}
\arrayrulecolor{black}
\multirow{5}{*}{\textbf{StartLux-Decision}} 
& Qwen3.5-0.8B & \underline{0.589} & \textbf{0.466} & 0.572 & 0.521 & 0.212 & 0.270 & 0.783 & 0.453 & 0.276 & 0.761 & 0.619 & 0.187 \\
& Qwen3.5-2B & 0.577 & 0.421 & 0.496 & 0.573 & 0.223 & 0.507 & 0.595 & 0.297 & 0.119 & 0.746 & 0.601 & 0.180 \\
& Qwen3.5-4B  & 0.578 & 0.459 & 0.556 & 0.508 & 0.193 & 0.162 & 0.875 & 0.660 & 0.554 & 0.784 & 0.642 & 0.451 \\
& Qwen3.5-9B & \textbf{0.590} & 0.452 & \textbf{0.577} & 0.433 & 0.164 & 0.162 & 0.878 & 0.642 & 0.486 & 0.783 & 0.650 & 0.380 \\
& Qwen3.5-27B & \textbf{0.590} & \underline{0.465} & \textbf{0.577} & 0.511 & 0.197 & 0.447 & 0.895 & 0.633 & 0.483 & 0.784 & 0.643 & 0.514 \\
\arrayrulecolor{myblue}
\cmidrule{1-14}
\arrayrulecolor{black}
\rulegroup{Open-source LLMs as Classifiers}
\multicolumn{2}{l}{\textbf{Qwen3.5-9B}} & 0.585 & 0.448 & 0.433 & 0.523 & 0.202 & 0.162 & 0.801 & 0.468 & 0.268 & 0.802 & 0.662 & 0.457 \\
\rulegroup{Open-source Tabular LLMs}
\textbf{TabuLa-8B} & Llama3-8B & 0.579 & 0.431 & 0.520 & 0.411 & 0.165 & 0.520 & 0.722 & 0.358 & 0.229 & 0.755 & 0.619 & 0.176 \\
\textbf{TableGPT-R1} & Qwen3-8B & 0.547 & 0.401 & 0.365 & 0.524\footnote{On Homesite-insurance, TableGPT-R1 does not finish thinking on 89\% of test records. These records are skipped and excluded from AUC, AP, and macro-F1; reported scores use the remaining 11\%.} & 0.238 & 0.203 & 0.761 & 0.438 & 0.429 & 0.609 & 0.424 & 0.403 \\
\rulegroup{Gradient-Boosted Tree Models}
\textbf{XGBoost} &  & 0.562 & 0.426 & 0.481 & \textbf{0.961} & \textbf{0.892} & \underline{0.861} & \underline{0.998}  & \underline{0.954} & \underline{0.972} & \underline{0.864}  & \underline{0.740} & \underline{0.694} \\
\textbf{LightGBM} &  & 0.558 & 0.430 & 0.492 & \underline{0.958} & \underline{0.887} & \textbf{0.863} & 0.997 & 0.949 & \textbf{0.974} & 0.849 & 0.720 & 0.676\\
\textbf{CatBoost} &  & 0.571 & 0.437 & 0.429 & \underline{0.958} & 0.885 & 0.857 & \textbf{0.999} & \textbf{0.992} & 0.955 & \textbf{0.867} & \textbf{0.746} & \textbf{0.712}\\
\bottomrule
\end{tabularx}
\endgroup

%% file: main.bbl
\begin{thebibliography}{23}
\providecommand{\natexlab}[1]{#1}
\providecommand{\url}[1]{\texttt{#1}}
\expandafter\ifx\csname urlstyle\endcsname\relax
  \providecommand{\doi}[1]{doi: #1}\else
  \providecommand{\doi}{doi: \begingroup \urlstyle{rm}\Url}\fi

\bibitem[{Bespoke Labs} et~al.(2026){Bespoke Labs}, Pimpalgaonkar, Ramesh, Dalal, and Sathiamoorthy]{nimble2026}
{Bespoke Labs}, Shreyas Pimpalgaonkar, Anirudha Ramesh, Pratik Dalal, and Maheswaran Sathiamoorthy.
\newblock {Nimble}.
\newblock Software repository, 2026.
\newblock URL \url{https://github.com/bespokelabsai/nimble}.

\bibitem[Borisov et~al.(2024)Borisov, Leemann, Se{\ss}ler, Haug, Pawelczyk, and Kasneci]{borisov2024tabularsurvey}
Vadim Borisov, Tobias Leemann, Kathrin Se{\ss}ler, Johannes Haug, Martin Pawelczyk, and Gjergji Kasneci.
\newblock Deep neural networks and tabular data: A survey.
\newblock \emph{IEEE Transactions on Neural Networks and Learning Systems (TNNLS)}, 35\penalty0 (6):\penalty0 7499--7519, 2024.
\newblock \doi{10.1109/TNNLS.2022.3229161}.

\bibitem[Chen \& Guestrin(2016)Chen and Guestrin]{chen2016xgboost}
Tianqi Chen and Carlos Guestrin.
\newblock {XGBoost}: A scalable tree boosting system.
\newblock In \emph{ACM International Conference on Knowledge Discovery and Data Mining (KDD)}, pp.\  785--794. ACM, 2016.
\newblock \doi{10.1145/2939672.2939785}.

\bibitem[Gardner et~al.(2024)Gardner, Perdomo, and Schmidt]{gardner2024tabula}
Josh Gardner, Juan~C. Perdomo, and Ludwig Schmidt.
\newblock Large scale transfer learning for tabular data via language modeling.
\newblock In \emph{Annual Conference on Neural Information Processing Systems (NeurIPS)}, volume~37, pp.\  45155--45205, 2024.
\newblock \doi{10.52202/079017-1435}.
\newblock URL \url{https://proceedings.neurips.cc/paper_files/paper/2024/hash/4fd5cfd2e31bebbccfa5ffa354c04bdc-Abstract-Conference.html}.

\bibitem[Garg(2026)]{garg2026imajev}
Mohit Garg.
\newblock {imajev}: An open {Jev}-style decision model for images and text.
\newblock Software repository, 2026.
\newblock URL \url{https://github.com/mohit67890/imajev}.
\newblock Version 1.1.0.

\bibitem[Grinsztajn et~al.(2022)Grinsztajn, Oyallon, and Varoquaux]{grinsztajn2022trees}
L{\'e}o Grinsztajn, Edouard Oyallon, and Ga{\"e}l Varoquaux.
\newblock Why do tree-based models still outperform deep learning on typical tabular data?
\newblock In \emph{Annual Conference on Neural Information Processing Systems (NeurIPS)}, volume~35, 2022.
\newblock \doi{10.52202/068431-0037}.
\newblock URL \url{https://proceedings.neurips.cc/paper_files/paper/2022/hash/0378c7692da36807bdec87ab043cdadc-Abstract-Datasets_and_Benchmarks.html}.

\bibitem[Hao et~al.(2026)Hao, Liang, Li, Luo, Li, and Zeng]{hao2026vistr}
Jianing Hao, Zhuowen Liang, Chunting Li, Yuyu Luo, Jie Li, and Wei Zeng.
\newblock {VisTR}: Visualizations as representations for time-series table reasoning.
\newblock \emph{IEEE Transactions on Visualization and Computer Graphics (TVCG)}, 2026.
\newblock \doi{10.1109/TVCG.2026.3741131}.

\bibitem[Hegselmann et~al.(2023)Hegselmann, Buendia, Lang, Agrawal, Jiang, and Sontag]{hegselmann2023tabllm}
Stefan Hegselmann, Alejandro Buendia, Hunter Lang, Monica Agrawal, Xiaoyi Jiang, and David Sontag.
\newblock {TabLLM}: Few-shot classification of tabular data with large language models.
\newblock In \emph{International Conference on Artificial Intelligence and Statistics (AISTATS)}, volume 206 of \emph{Proceedings of Machine Learning Research}, pp.\  5549--5581. PMLR, 2023.
\newblock URL \url{https://proceedings.mlr.press/v206/hegselmann23a.html}.

\bibitem[{HITsz-TMG}(2026)]{hitstmg2026jevembed}
{HITsz-TMG}.
\newblock {JevEmbed}.
\newblock Software repository, 2026.
\newblock URL \url{https://github.com/HITsz-TMG/JevEmbed}.

\bibitem[Hollmann et~al.(2025)Hollmann, M{\"u}ller, Purucker, Krishnakumar, K{\"o}rfer, Hoo, Schirrmeister, and Hutter]{hollmann2025tabpfn}
Noah Hollmann, Samuel M{\"u}ller, Lennart Purucker, Arjun Krishnakumar, Max K{\"o}rfer, Shi~Bin Hoo, Robin~Tibor Schirrmeister, and Frank Hutter.
\newblock Accurate predictions on small data with a tabular foundation model.
\newblock \emph{Nature}, 637:\penalty0 319--326, 2025.
\newblock \doi{10.1038/s41586-024-08328-6}.
\newblock URL \url{https://www.nature.com/articles/s41586-024-08328-6}.

\bibitem[Hu et~al.(2022)Hu, Shen, Wallis, Allen-Zhu, Li, Wang, Wang, and Chen]{hu2022lora}
Edward~J. Hu, Yelong Shen, Phillip Wallis, Zeyuan Allen-Zhu, Yuanzhi Li, Shean Wang, Lu~Wang, and Weizhu Chen.
\newblock {LoRA}: Low-rank adaptation of large language models.
\newblock In \emph{International Conference on Learning Representations (ICLR)}, 2022.
\newblock URL \url{https://openreview.net/forum?id=nZeVKeeFYf9}.

\bibitem[Ke et~al.(2017)Ke, Meng, Finley, Wang, Chen, Ma, Ye, and Liu]{ke2017lightgbm}
Guolin Ke, Qi~Meng, Thomas Finley, Taifeng Wang, Wei Chen, Weidong Ma, Qiwei Ye, and Tie-Yan Liu.
\newblock {LightGBM}: A highly efficient gradient boosting decision tree.
\newblock In \emph{Annual Conference on Neural Information Processing Systems (NIPS)}, volume~30, pp.\  3146--3154, 2017.
\newblock URL \url{https://proceedings.neurips.cc/paper/2017/hash/6449f44a102fde848669bdd9eb6b76fa-Abstract.html}.

\bibitem[Kwok et~al.(2026)Kwok, Kang, Suresh, Saad-Falcon, Pavone, R{\'e}, and Mirhoseini]{kwok2026clm}
Jacky Kwok, Hangoo Kang, Tarun Suresh, Jon Saad-Falcon, Marco Pavone, Christopher R{\'e}, and Azalia Mirhoseini.
\newblock Contrastive language models.
\newblock Project documentation, 2026.
\newblock URL \url{https://github.com/Contrastive-LM/CLM}.

\bibitem[Nguyen(2026)]{quyet2026}
Chinh Nguyen.
\newblock {Quyet} 1.0: Calibrated decision models.
\newblock Software repository, 2026.
\newblock URL \url{https://github.com/ncchinh/quyet/tree/v1.0.0}.
\newblock Version 1.0 documentation.

\bibitem[{OpenAI}(2026)]{openai2026decisions}
{OpenAI}.
\newblock Decisions {API}.
\newblock API documentation, 2026.
\newblock URL \url{https://developers.openai.com/api/docs/guides/decisions}.

\bibitem[Prokhorenkova et~al.(2018)Prokhorenkova, Gusev, Vorobev, Dorogush, and Gulin]{prokhorenkova2018catboost}
Liudmila Prokhorenkova, Gleb Gusev, Aleksandr Vorobev, Anna~Veronika Dorogush, and Andrey Gulin.
\newblock {CatBoost}: Unbiased boosting with categorical features.
\newblock In \emph{Annual Conference on Neural Information Processing Systems (NeurIPS)}, volume~31, pp.\  6638--6648, 2018.
\newblock URL \url{https://proceedings.neurips.cc/paper_files/paper/2018/hash/14491b756b3a51daac41c24863285549-Abstract.html}.

\bibitem[Qu et~al.(2026)Qu, Holzm{\"u}ller, Varoquaux, and Le~Morvan]{qu2026tabiclv2}
Jingang Qu, David Holzm{\"u}ller, Ga{\"e}l Varoquaux, and Marine Le~Morvan.
\newblock {TabICLv2}: A better, faster, scalable, and open tabular foundation model.
\newblock In \emph{International Conference on Machine Learning (ICML)}, volume 306 of \emph{Proceedings of Machine Learning Research}, pp.\  102477--102555. PMLR, 2026.
\newblock URL \url{https://proceedings.mlr.press/v306/qu26a.html}.

\bibitem[Su et~al.(2024)Su, Wang, Ye, Zhou, Zhang, Chen, Zhu, Wang, Xu, Chen, Li, Lan, Tian, Yuan, Zhao, Zhou, Shou, Zha, Long, Li, Wu, Zhang, Huang, Yang, Zhang, Ye, Zhu, Hu, Gu, Sun, Li, Yang, and Xiao]{su2024tablegpt2}
Aofeng Su, Aowen Wang, Chao Ye, Chen Zhou, Ga~Zhang, Gang Chen, Guangcheng Zhu, Haobo Wang, Haokai Xu, Hao Chen, Haoze Li, Haoxuan Lan, Jiaming Tian, Jing Yuan, Junbo Zhao, Junlin Zhou, Kaizhe Shou, Liangyu Zha, Lin Long, Liyao Li, Pengzuo Wu, Qi~Zhang, Qingyi Huang, Saisai Yang, Tao Zhang, Wentao Ye, Wufang Zhu, Xiaomeng Hu, Xijun Gu, Xinjie Sun, Xiang Li, Yuhang Yang, and Zhiqing Xiao.
\newblock {TableGPT2}: A large multimodal model with tabular data integration.
\newblock \emph{arXiv preprint arXiv:2411.02059}, 2024.
\newblock URL \url{https://arxiv.org/abs/2411.02059}.

\bibitem[{TypeSafe}(2026)]{typesafe2026jev}
{TypeSafe}.
\newblock {Jev} 1.14.
\newblock Model changelog, 2026.
\newblock URL \url{https://docs.typesafe.ai/changelog}.
\newblock Model ID: \texttt{jev-1.14.0}.

\bibitem[Yang et~al.(2025)Yang, Huang, Yuan, Zha, Tang, Yang, Wang, Wei, Li, Ye, Chen, Zhang, Zhou, Wang, Chen, and Zhao]{yang2025tablegptr1}
Saisai Yang, Qingyi Huang, Jing Yuan, Liangyu Zha, Kai Tang, Yuhang Yang, Ning Wang, Yucheng Wei, Liyao Li, Wentao Ye, Hao Chen, Tao Zhang, Junlin Zhou, Haobo Wang, Gang Chen, and Junbo Zhao.
\newblock {TableGPT-R1}: Advancing tabular reasoning through reinforcement learning.
\newblock \emph{arXiv preprint arXiv:2512.20312}, 2025.
\newblock URL \url{https://arxiv.org/abs/2512.20312}.

\bibitem[Ye et~al.(2025)Ye, Li, Zhao, Guo, and Chang]{ye2025llmdt}
Hangting Ye, Jinmeng Li, He~Zhao, Dandan Guo, and Yi~Chang.
\newblock {LLM} meeting decision trees on tabular data.
\newblock \emph{arXiv preprint arXiv:2505.17918}, 2025.
\newblock URL \url{https://arxiv.org/abs/2505.17918}.

\bibitem[Zhang et~al.(2026)Zhang, Ye, and Zha]{zhang2026typedtabular}
Baowen Zhang, Hangting Ye, and Hongyuan Zha.
\newblock Typed decision models on tabular data.
\newblock \emph{arXiv preprint arXiv:2610.19536v1}, 2026.
\newblock URL \url{https://arxiv.org/abs/2610.19536v1}.

\bibitem[Zhuang et~al.(2026)Zhuang, Su, Pan, Wong, Chen, and Kuo]{startlux2026}
Xialie Zhuang, Zunhai Su, Jia Pan, Ngai Wong, Guanhua Chen, and Chuan-Wei Kuo.
\newblock {StartLux-Decision}: {AutoThink} decision models with reinforcement learning for calibrated deliberative decisions.
\newblock \emph{arXiv preprint arXiv:2610.17309}, 2026.
\newblock URL \url{https://arxiv.org/abs/2610.17309}.

\end{thebibliography}
